\documentclass[11pt]{article}
\usepackage[a4paper,margin=2.4cm]{geometry}
\usepackage[T1]{fontenc}
\usepackage[utf8]{inputenc}
\usepackage{lmodern,microtype}
\usepackage{amsmath,amssymb}
\usepackage{graphicx}
\usepackage{booktabs}
\usepackage{caption}
\usepackage{cite}
\usepackage[colorlinks=true,linkcolor=blue!50!black,citecolor=blue!50!black,urlcolor=blue!50!black]{hyperref}
\usepackage{xcolor}
\usepackage{placeins}
\newcommand{\relL}{rel-$L^2$}
\newcommand{\colhead}[1]{\begin{tabular}[t]{@{}c@{}}#1\end{tabular}}
\newif\ifmeshfourmain \meshfourmainfalse  
\newif\ifbumper \bumpertrue  
\newif\ifmeshdisc \meshdisctrue  
\newif\ifvalphoto \valphototrue  
\newcommand{\figorplaceholder}[3]{\IfFileExists{#2}{\includegraphics[width=#1]{#2}}{\fbox{\parbox{#1}{\centering\vspace{2.5em}\textcolor{red}{Figure to be generated: \texttt{\detokenize{#2}}}\\[0.3em]\small #3\vspace{2.5em}}}}}
\title{\textbf{CrashBoxNet and CrashBoxSim: A Neural Full-Field Surrogate and an Open Dataset for Progressive Crushing}}
\author{R. Sala\\[2pt] \small \texttt{ramses.sala@mytum.de}}
\date{December 2026}

\begin{document}
\maketitle

\begin{abstract}
Resource-efficient representation of transient dynamic structural response under axial crushing is challenging for simulations and data-driven models. Nonlinear deformations, progressive folding, and contact are difficult for full-field surrogates, while open, computationally affordable datasets are rare in this domain.
This work presents CrashBoxSim, an open simulation model and full-field dataset of the progressive axial crushing of thin-walled aluminum tubes. The simulation model runs on the open-source solver OpenRadioss in minutes per case; its settings are selected on part of the published Langseth--Hopperstad experiments and compared with the remaining, held-out tests.
The dataset contains crush trajectories of displacement, stress, and plastic strain for 193 designs with varying wall thickness and impact velocity.
As a lightweight baseline, CrashBoxNet is presented, a compact transformer with a Transolver physics-attention backbone that predicts these fields over the response history and trains in under two hours on a single consumer GPU.
Two variants are investigated: one with a space-time decoder and one whose readout keeps the plastic strain from decreasing. Reference results for CrashBoxNet, two further neural surrogates (PhysicsNeMo GeoTransolver and a DeepONet), and a classical reduced-order model illustrate the use of the dataset. They show that assessing a surrogate's performance depends on the criterion, the statistic, and the designs considered, and that accurate final-state fields alone do not guarantee a physically consistent trajectory. The simulation models, dataset, evaluator, and baseline model are released as archived records under open licenses and can be used for benchmarking full-field surrogates.
\end{abstract}


\section{Introduction}\label{sec:intro}

Finite Element Method (FEM) simulations can be useful for evaluating dynamic nonlinear structural response behavior. In engineering applications, the trade-off between their accuracy and computational cost has motivated the use of various forms and types of surrogates for concept screening and structural design  optimization, where many configurations need to be evaluated.
Early surrogate modeling developed as scalar metamodeling, in which a quantity of interest (QoI) is modeled using for example response surface methodologies \cite{boxwilson1951} or other statistical regression models such as kriging and Gaussian Processes \cite{sacks1989}. Particularly in nonlinear dynamics and crashworthiness, the scalar surrogate approach has dominated engineering practice for decades, with outputs such as peak acceleration, intrusion, and head injury criterion (HIC) values used to characterize the overall response of the structure~\cite{fang2005,fang2017}.
In the context of FEM modeling this approach can be extended to so-called full-field surrogates which aim to estimate or predict the spatial distribution and evolution of deformation, stress, and plastic strain, providing a more detailed representation of structural response.
Full-field model predictions can support comparisons and analysis of design variants, enabling the interpretation of spatial patterns and deformation mechanisms under particular load cases.

The route to full-field prediction came through model order reduction. Proper Orthogonal Decomposition (POD) methods represent entire fields in a low-dimensional basis extracted from simulation ``snapshots'' \cite{lumley1967,sirovich1987}. However, explicit nonlinear dynamics responses, such as crash and impact, are generally considered to be difficult for reduced-order models (ROMs) due to the intricate nonlinearities caused by contact, buckling, and other bifurcation phenomena that can challenge the smooth, low-dimensional manifold assumption. Reduced-order models developed specifically for crash and impact have addressed some of these difficulties~\cite{czech2022,lesjakduddeck2023} (\S\ref{sec:related}).

More recently, developments in the field of machine-learned full-field surrogates for advanced transient
nonlinear engineering simulations have been advancing rapidly. Much of the
architectural progress has been driven by applications that required representing and modeling flow fields, typically based on computational fluid dynamics (CFD) simulations,
through machine learning (ML) methods such as neural operators and physics-attention transformers
\cite{fno,gino,transolver,geotransolver}. For mesh-based dynamics, many important approaches build on graph neural network (GNN) simulators~\cite{gns,mgn}.
A small subset of these architectures has since also been applied to structural impact and explicit dynamics, the main topic and application area of the present study.

Full-field ML surrogates for explicit transient crash dynamics have a relatively short history. An early demonstration addressed mesh-deformation prediction for axially crushed rectangular tubes \cite{kohar2021}. More recent work has moved to mesh-native graph and transformer architectures and structures such as a bumper beam \cite{physicsnemo,flarecrash} and full-vehicle impacts \cite{nabian2026,carcrashnet,crashgnn}.

Two considerations motivate the work presented here. First, several recently published explicit-dynamics ML-surrogate demonstrations \cite{carcrashnet,nabian2026} address impressive large full-vehicle and industrial-scale problems, which however require substantial computational resources, and for which the data sets were not yet publicly available at the time of writing. Occasionally, smaller and more accessible examples such as the bumper example are used \cite{physicsnemo, bumperdata, altairbumper}, for which the deformations are, however, relatively small and localized. Open, computationally affordable benchmark models and datasets on explicit crash dynamics targeting severe progressive folding are still relatively scarce. Second, a surrogate's performance on one crash example need not carry over to another, so that further inexpensive examples and openly available baseline models with code and weights are useful and make it easier to compare new methods against a set of common references.

Progressive folding of a crush member concentrates the interesting physical challenges: plastic hinges travel along the wall, self-contact closes the folds, and a large fraction of the structure plastifies with large nonlinear deformations. Besides the interesting physical challenges, the topic matters for practical crashworthiness, because the crush member is the component designed to absorb energy through deformation.
Investigations on thin-walled crash tubes are also of interest in experimental work. Relatively well documented experimental results such as the Langseth--Hopperstad axial-crushing tests \cite{langseth, langseth1994} provide established experimental validation cases. Also, the work in \cite{kohar2021} supports the interest in this regime. Although reports and descriptions of some corresponding simulation models have been published \cite{langseth1999}, to the author's knowledge, neither the simulation models, data, nor corresponding ML model for these tests have been released publicly.
A simple and computationally affordable component-level dataset in this regime would therefore complement the few existing datasets by focusing on the physical representation challenges central to energy absorption, rather than directly targeting full-vehicle system complexity.

This paper aims to make four contributions.
\begin{enumerate}
\item \emph{An open simulation model} (\S\ref{sec:simmodel}). Reproducible, parameterized models of progressive axial crushing in 3 and 4 mm mesh variants at a computational cost of minutes per case; input decks in LS-DYNA format compatible with the open-source OpenRadioss solver \cite{openradioss} (since recently OpenCourant \cite{opencourant}), modeled on the Langseth--Hopperstad experiments \cite{langseth} and following the validated finite-element models of the same test series \cite{langseth1994,langseth1999}. 
\item \emph{A transient full-field dataset} (\S\ref{sec:contents}, \S\ref{sec:metrics}). 193 designs with varying wall thickness and impact velocity: a nested space-filling training design, validation and independent test designs, and nine of the experimental tests as (held-out) test cases. Shell stress and plastic strain are retained at the five through-thickness integration points. Per-field performance metrics are provided and an evaluator allows later methods to be compared on identical splits. An additional 4\,mm mesh companion version of the dataset reduces the cost of model training even further.
\item \emph{A lightweight baseline for neural surrogates} (\S\ref{sec:model}). CrashBoxNet, a compact (3.86\,M-parameter) transformer
assembled from established components of the Transolver physics-attention family \cite{transolver}, maps the undeformed mesh and the
two design inputs to the full trajectory in a single forward pass. It combines conditioning of every block on the design (FiLM),
connectivity-free attention with the mesh edges used only as supervision in a gradient term of the loss, and a one-shot per-field
readout. Two variants are investigated: CrashBoxNet-M, whose readout keeps the plastic strain non-decreasing by construction, and
CrashBoxNet-ST, which tests an explicit coupling of the output frames; an ablation isolates the effect of each component. CrashBoxNet
trains in under two hours on a single consumer GPU (RTX 3090) and is released with code and weights.
\item \emph{Baselines, reference results and performance criteria considerations} (\S\ref{sec:results}). On the same data, and with all models configured on the validation designs, CrashBoxNet is set beside the external PhysicsNeMo GeoTransolver crash surrogate \cite{physicsnemo,geotransolver} in a configuration based on its public crash example (hereafter GeoTransolver), a size-matched DeepONet \cite{deeponet}, a nearest-design sanity check and a classical  POD with Gaussian-process interpolation (POD--GP), over global, local, and trajectory-consistency criteria.
\end{enumerate}
The reference results are meant as a starting point against which further methods can be measured, not as a comparison of architectures, because the study covers one geometry family on a fixed mesh with two design parameters and the pipelines are evaluated as configured. The simulation models with their design-of-experiments (DoE) generator \cite{crashboxsim} and the dataset with the official evaluator and the CrashBoxNet baseline \cite{crashboxdata} are released as archived records under open licenses (CC BY 4.0 and Apache-2.0), so that the simulations can be reproduced and additional data can be generated for further surrogate-model studies.

\section{Related work}\label{sec:related}

\paragraph{Crash experiments, simulations and surrogates.} 
The investigation and modeling of axial crush and crash of structures have a history that predates the recent neural full-field models that are the focus of this work.
Analytical models of progressive crash folding date back to
\cite{alexander1960,pugsley1960} and were consolidated in the super-folding element theory in \cite{wierzbicki1983}. 
Explicit FEM simulation of
dynamic crash became more practical for general structures with the development of appropriate shell elements, contact algorithms and solvers such as DYNA3D \cite{belytschko1984,hallquist1985}.
FEM model development and validation for crashboxes was typically based on foundational experimental studies and benchmarks such as the Langseth--Hopperstad axial-crushing tests \cite{langseth} and the corresponding finite-element models \cite{langseth1994,langseth1999}. 
 
For decades crash surrogate modeling focused on predicting scalars, global crashworthiness indicators or integral outputs using response-surface and metamodel methods for crash QoIs \cite{fang2005,fang2017}, rather than full transient fields. QoI-surrogate approaches are up to today still of interest in the context of crashworthiness optimization and the associated algorithm selection and hyperparameter tuning using representative surrogates \cite{long2025surrogate, sala2026statistical} and earlier in \cite{sala2016representative,sala2014optimization}. 
However, basic crash QoI-surrogates discard the spatio-temporal structure of the deformations and therefore cannot show the physical mechanisms of how or why a design fails.
Between scalar QoIs and full fields, Sakaridis et al.~\cite{sakaridis2022} used a fully-connected neural network to predict the force history of axially crushed circular tubes for varying tube height and impact velocity. 

Several complementary lines of work approximate the full transient response fields. Projection-based and data-driven reduced-order approaches have been developed for
nonlinear finite-element models in general and for crash and impact in
particular. For nonlinear problems, hyper-reduction methods enable the efficient evaluation of nonlinear internal force terms \cite{ryckelynck2005,farhat2014,faust2026}.
Reduced-order models developed specifically for crash and impact have addressed some of the difficulties caused by contact and buckling with hyper-reduction~\cite{czech2022}, supported by efficient basis construction for large models~\cite{bachduddeck2019}. Nonlinear-manifold reductions that relax the linear-subspace assumption have also been developed, in general with deep autoencoders~\cite{leecarlberg2020} and, in first results, for crash~\cite{lesjakduddeck2023}.

In the present work, the simulation model follows the published shell models of the Langseth--Hopperstad test series \cite{langseth1994,langseth1999}, but is built for an open-source solver and released (\S\ref{sec:simmodel}). The crush shortening is kept as a scalar QoI beside the fields (\S\ref{sec:metrics}), and a POD-based reduced-order model is included as the classical counterpart to the neural full-field surrogates
discussed next (\S\ref{sec:pod}).

\paragraph{Neural full-field surrogates.}
An early ML approach that went beyond scalar QoIs for dynamic axial crushing of crush tubes was \cite{kohar2021} that used a voxel-based 3D convolutional neural network (CNN) autoencoder approach combined with long short-term memory (LSTM) networks.
Since then, learned simulators and neural full-field surrogates for mesh-based mechanics and computational physics more broadly have developed rapidly, with architectures that increasingly operate directly on unstructured meshes and point clouds.
Two lines of this development are relevant here and are outlined first, before returning to crash applications: autoregressive mesh simulators, and neural operators with their transformer variants.

For mesh-based dynamics, many important approaches build on graph networks~\cite{battaglia2018} and the GNN simulators derived from them~\cite{gns,mgn}. These simulators predict
one time step and roll out autoregressively; they achieve strong accuracy on mesh dynamics
(including a quasi-static hyper-elastic plate deformed by a kinematic actuator in \cite{mgn}) but accumulate error over long horizons, which has
motivated dedicated stabilization strategies \cite{brandstetter} as well as hybrid local--global
processors that interleave global token attention with local message passing for impact and
elastoplasticity \cite{mgnt}; recurrent latent models have likewise been used to predict
transient full-field stress sequences on regular grids \cite{neurodynastress}.
The models of this study do not roll out but predict all output frames at once (\S\ref{sec:formulation}); graph-based and autoregressive simulators are not evaluated here and are a natural extension (\S\ref{sec:conclusion}).

Operator-learning families include Fourier neural operators \cite{fno} and their geometry-aware extensions \cite{geofno,gino},
DeepONet \cite{deeponet}, and the general neural-operator framework \cite{kovachki}. In this work
a DeepONet is evaluated as a non-Transolver neural operator baseline (\S\ref{sec:headtohead}).
Attention-based PDE surrogates \cite{galerkin,gnot,oformer} led to Transolver's physics attention
\cite{transolver}, which replaces per-node attention with attention among learned slices at
linear cost. This is the backbone used both by GeoTransolver and by CrashBoxNet.
GeoTransolver \cite{geotransolver} extends this backbone with persistent multi-scale geometric
context, developed largely on aerodynamic benchmarks before its crash application \cite{flarecrash}.
Some of these models are general-purpose and operate on discretized fields over arbitrary mesh geometries and have been trained and applied to a broad range of FEM and other mesh-based physics simulations \cite{physicsnemo, geotransolver}.
Divided space-time attention for video \cite{timesformer} inspires the CrashBoxNet-ST variant studied
in \S\ref{sec:stdecoder}.

Building on these architectures, full-field neural crash surrogates have recently
been presented and demonstrated on an OpenRadioss bumper beam in mild bending (GeoTransolver in PhysicsNeMo~\cite{physicsnemo,geotransolver}), on full-vehicle impact with hierarchical graph architectures
\cite{nabian2026}, and on large crash datasets with hierarchical neural solvers \cite{carcrashnet}.
The GeoTransolver architecture has since been applied to industrial crash prediction at bumper
and body-in-white scale, where a low-rank attention backend reduces memory usage on
$\sim$400k-node meshes \cite{flarecrash}. Another approach targeting
full-vehicle crash load cases that combines local mesh message passing, dynamically reconstructed
contact edges, and global token attention reported large gains from the explicit contact
representation in autoregressive rollout \cite{crashgnn}. Some of these recent studies operate at full-vehicle scale \cite{nabian2026,carcrashnet,crashgnn}, with datasets, compute, and
architectures sized accordingly. The respective transient crash responses have been predicted using both autoregressive rollout and direct prediction of output frames \cite{physicsnemo,flarecrash,crashgnn}. In the present work, two models of this line are evaluated on a much smaller problem: the PhysicsNeMo GeoTransolver in a configuration based on its public crash example, and CrashBoxNet, a compact model of the same Transolver family (\S\ref{sec:model}).

\paragraph{Benchmarks and datasets for machine-learned surrogates.} Shared datasets with fixed splits and
metrics have become an important part of the field, for example for partial differential
equations \cite{pdebench,thewell}, airfoil flows \cite{airfrans}, and vehicle aerodynamics
\cite{drivaernetpp}. For airfoil flows in particular, small and openly released setups such as
that of Thuerey et al.~\cite{thuerey2020} (with code and data) and the AirfRANS dataset with
fixed tasks and baselines \cite{airfrans} have served as accessible starting points for new
surrogate methods.

For explicit crash dynamics, studies with public datasets were rare until recently. At
vehicle scale, several full-field surrogate studies have been presented
\cite{carcrashnet,nabian2026,flarecrash,crashtral}, but, to the author's knowledge, their data were not or not yet publicly
available at the time of writing (December 2026). One exception is SHIFT-Crash
\cite{shiftcrash}, which provides, under a non-commercial licence, about 5200
frontal-impact simulations of a single parametrically morphed vehicle in 1.4\,TB of data,
a scale less suited as an accessible starting point. Smaller public bumper-beam examples
\cite{physicsnemo,bumperdata,altairbumper} involve relatively mild, localized deformation.
For axially crushed thin-walled tubes, several simulation datasets have been deposited
\cite{bangshin2026,anand2024,anand2024data,saber2025xylem}. They provide
force--displacement or energy histories and scalar crashworthiness metrics, in part with
the input decks, and thereby support surrogates of the global response. None of them
contained full-field results at the time of writing. 
To the author's knowledge, no available dataset yet provides simulation input decks for an open source solver
together with full-field results for the progressive axial crushing of thin-walled tubes.

\paragraph{Relation to the present work.}
The present work provides the nodal and element fields (displacement, von Mises stress
and equivalent plastic strain through the thickness) of 193 designs on two mesh variants
in a ready-to-train format, together with the input decks needed to regenerate every
analysis. It follows the same principles as the CFD and PDE benchmarks cited above
(released data, fixed splits, an official evaluator and reference results) for a small
structural-impact problem with an experimental reference.
The settings of the simulation model are selected on part of the Langseth--Hopperstad tests, and the simulations of the nine held-out tests form a separate test set, so that surrogate results can be compared with both the simulations and the experiments (\S\ref{sec:threeway}).
The dataset is complementary in scale and intent to the full-vehicle studies above and
returns to the axial crushing of thin-walled tubes addressed in \cite{kohar2021}, targeting
a compact component-level problem in a severe-deformation regime, with reference results
for a small set of pipelines rather than a broad cross-architecture comparison. Whereas
plastic deformation in full-vehicle crash cases is typically confined to a limited part of
the model, the progressive-folding cases studied here involve plastic deformation in most
of the structure. The emphasis is therefore on physical representation and field accuracy
rather than scale. On a small but severe problem with short, manageable simulations, shell
stress and strain magnitudes are retained at the integration points through the thickness,
preserving their through-thickness variation (\S\ref{sec:data}), whereas the public bumper
example \cite{physicsnemo} provides a single value per element. Selected temporal and
geometric diagnostics complement the field-accuracy evaluation (\S\ref{sec:validity}).

\section{The CrashBoxSim simulation model and dataset}\label{sec:data}

\subsection{Simulation model}\label{sec:simmodel}

\begin{figure}[htbp]\centering
\figorplaceholder{0.5\textwidth}{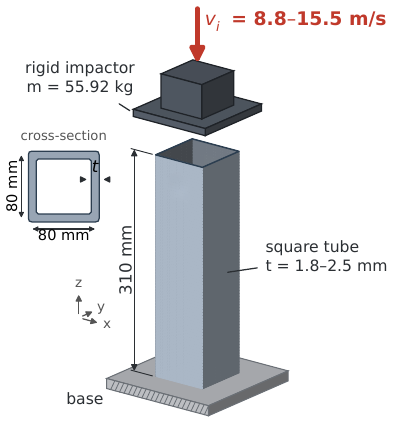}{Schematic: tube, clamp, rigid impactor at $v_i$; trigger ring 130\,mm above the clamp ($\pm x$ walls in, $\pm y$ walls out); corner material; 3\,mm mesh.}
\caption{Schematic of the simulation set-up: square AA6060-T4 aluminum tube of wall thickness $t$, clamped at the base and
impacted axially by a rigid mass at velocity $v_i$; the cosine imperfection on the node ring 130\,mm above the clamp seeds the
symmetric folding mode.}
\label{fig:setup}
\end{figure}

\paragraph{Structure and loading.}
The simulation model represents a square thin-walled extruded aluminum tube specimen, the ``crash box'' (with a width 80\,mm, free length 310\,mm, wall thickness 1.8--2.5\,mm, and material AA6060-T4) that is crushed axially by a rigid
mass of 55.92\,kg impacting at 8.8--15.5\,m/s (Figure~\ref{fig:setup}). This setup approximately
matches a subset of the Langseth--Hopperstad dynamic physical test series and corresponding simulations \cite{langseth1994,langseth,langseth1999}. More specifically, it models the
T4 temper (21 tests, wall thickness 1.80--2.46\,mm in three gauge groups, projectile velocities 8.5--15.7\,m/s). 
In the tests, the projectile (55.18\,kg) strikes a loose 0.74\,kg cover
plate on the specimen. 
Following the validated (but not publicly available) shell models of the same test series described in \cite{langseth1994,langseth1999}, the simulation models this as one rigid body of the combined mass at the common velocity after impact. This effective velocity is then modeled as: $v_i=(55.18/55.92)\,v_0\approx0.987\,v_0$, obtained from momentum conservation.

\paragraph{Solver and mesh.}
The simulations are run in OpenRadioss \cite{openradioss}
\footnote{The dataset was created and tested with an OpenRadioss source build of 28 July 2026. The simulation models are also tested on the open-source continuation project OpenCourant \cite{opencourant}.} 
using compatible LS-DYNA-format input decks. 
The geometry was represented by a fixed 3\,mm shell mesh (27 elements per face, 103 axially; 11\,232 nodes / 11\,124 shells), selected by a mesh study described in Appendix~\ref{app:meshconv}. 
In addition, a 4\,mm shell mesh with 6\,320 nodes is also provided, together with simulation response fields in the data set (see Appendix~\ref{sec:mesh34}). 
The mesh topology (node and element numbering) is identical across designs.
The wall thickness and impact velocity are the two variables describing different experiment inputs. 
Further solver settings are summarized in Appendix~\ref{app:solver}; the complete settings are contained in the released input decks \cite{crashboxsim}.

\paragraph{Imperfection, material and solver repeatability.}
As in \cite{langseth1994,langseth1999}, imperfections are modeled as cosine imperfections: 
$\delta=\delta_0\cos(\pi x/b)$ with $\delta_0=0.03$\,mm, which is the order of the measured out-of-flatness of the extrusions. 
The imperfection is placed on the node ring closest to 130 mm above the clamp and applied to all four walls with alternating signs.
The inner corner radii of the extrusion carry slightly more material than the nominal wall. 
Based on measurements in \cite{langseth} of the actual area w.r.t. the nominal cross-section area, an additional 2\,\% of the cross-section area is represented by an increased nodal shell thickness along the four corner node lines.
Plasticity is isotropic (J2) with the two-term Voce hardening laws fitted in \cite{langseth1999} to
quasi-static tensile tests of each gauge (1.8, 2.0, and 2.5\,mm); for intermediate wall thicknesses these laws are interpolated
(Appendix~\ref{app:solver}).
As in \cite{langseth1999}, the material is treated as strain-rate insensitive. Shells carry five through-thickness integration points.
The explicit solver is not bitwise repeatable in multi-threaded runs. 
Sixteen dataset designs, rerun with the same decks, solver
build, and thread count, differ in result from the stored dataset by 0.025\,\% in final-frame displacement, 0.011\,\% in
the crush QoI, 1.1\,\% in all-layer stress, and 0.24\,\% in all-layer strain (relative $L^2$, \S\ref{sec:metrics}). These computational sensitivity results provide a comparative reference scale for later differences in surrogate errors.

\subsection{Model selection and validation against experiment}\label{sec:validation}
Important experimental quantities are the permanent axial displacement $w_p$ of each test \cite{langseth} and the mean crush force $F_{md}=\tfrac12 M v_i^2/w_p$. The 21 tests form ten groups of nominally identical tests. 
The imperfection, the corner treatment, and the material implementation
were chosen on one test from each of five groups (the selection tests), at the corners and the center of the experimental thickness--velocity range
(T4-1.8-6D, T4-1.8-3D, T4-2.0-5D, T4-2.5-6D, T4-2.5-2D). 
Together with their repeats, these five groups contain eleven tests, the development tests. 
The nine tests of the four other groups are held out (their measurements were not used for any choice of the simulation model or the surrogates), and one test lies below the velocity range. 
On the 3\,mm mesh, the mean absolute error in $w_p$ over all 21 tests is 7.6\,\%: 6.9\,\% on the development tests and 9.1\,\% on the
held-out tests (Appendix~\ref{app:meshconv}, Table~\ref{tab:valid21}). 
For comparison, repeated nominally identical experimental tests result in about $\pm$2--3\,\% reproducibility. The corresponding simulations reported in \cite{langseth1999} have an error of 9.1\,\% on the nine tests simulated there against 5.7\,\% for the present model on those tests.

\begin{figure}[htbp]\centering
\figorplaceholder{\textwidth}{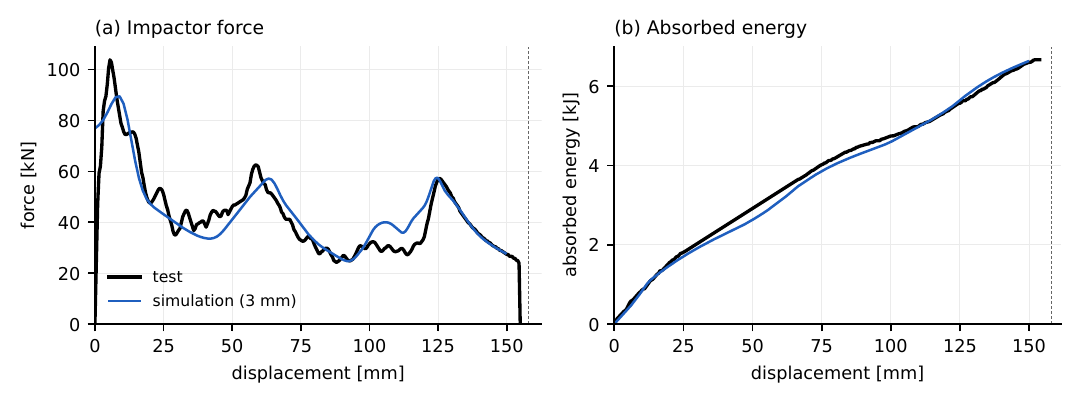}{T4-2.5-7D: impactor force and absorbed energy vs displacement, test vs simulation (3 mm).}
\caption{Comparison of experimental test T4-2.5-7D vs the simulation on the 3\,mm mesh: (a) impactor force-displacement and (b) absorbed energy over the displacement. Test
curves digitized from \cite{langseth}. Simulated force from the impactor momentum (low-pass filtered at 1.02\,kHz as the test
signal).}
\label{fig:valexample}
\end{figure}

For test T4-2.5-7D, one of the development tests, photographs of the deformed specimen and measured force histories are published \cite{langseth1994,langseth,langseth1999}. 
For this test the comparison can therefore go beyond the permanent displacement: Figure~\ref{fig:valexample} compares the impactor force and the absorbed energy over the displacement with the
test curves of \cite{langseth}.
The test folded from
the clamped end, with the center of the fold pack about 39\,mm above the clamp; the simulation places it at 42\,mm\ifvalphoto{} (Figure~\ref{fig:valphoto})\fi{}. In general, the fold location of the T4 tests is not deterministic (folding from either end is reported in \cite{langseth}), so
this comparison only illustrates rather than validates the fold pattern.

\ifvalphoto
\begin{figure}[htbp]\centering
\figorplaceholder{0.7\textwidth}{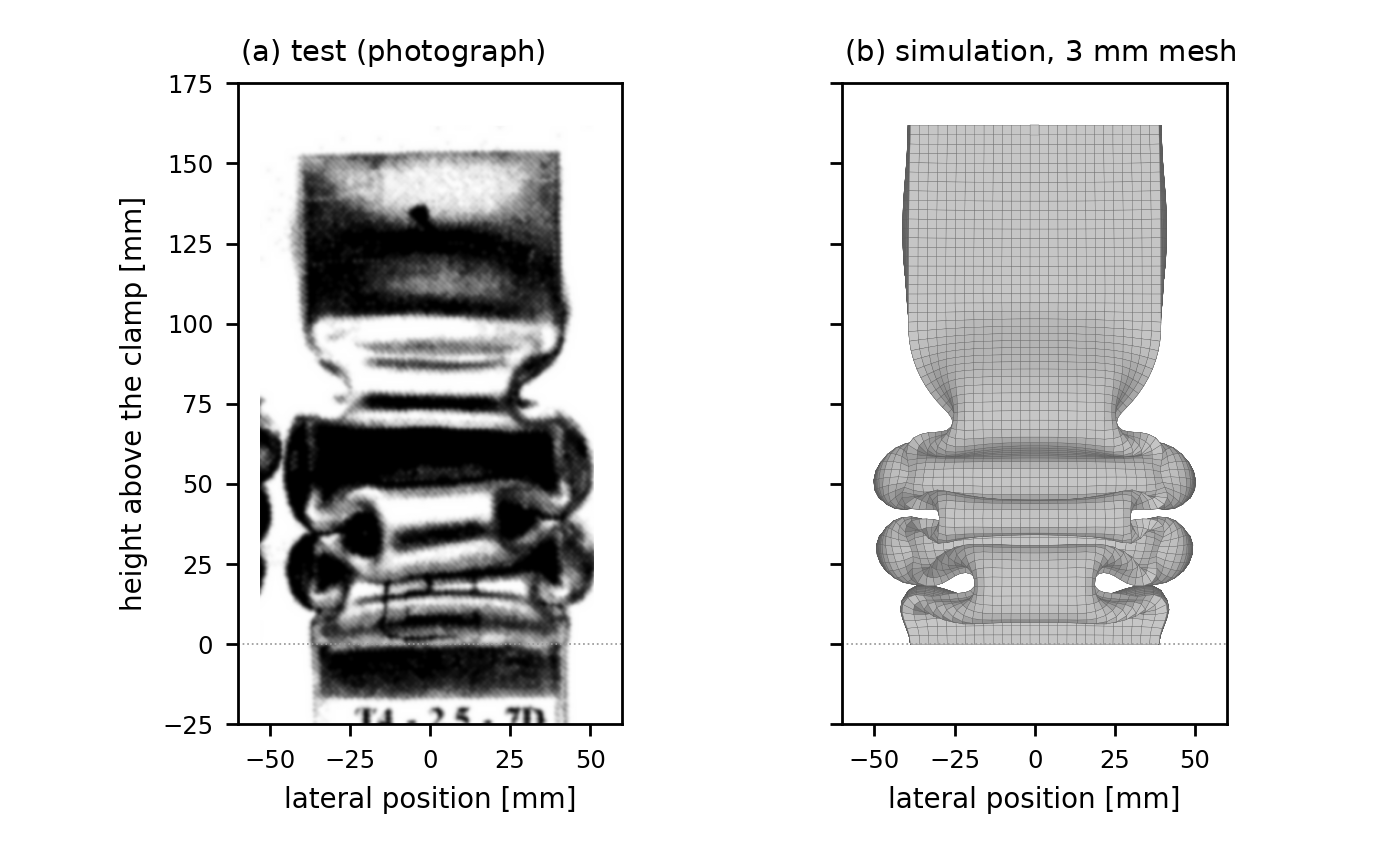}{T4-2.5-7D: photograph of the tested specimen next to the simulated final shape.}
\caption{Final deformed shape of test T4-2.5-7D: (a) photograph of the tested specimen, reprinted from \cite{langseth1994} with permission from WIT Press (not covered by the license of this article), and (b) the simulated
final shape on the 3\,mm mesh, side views on the same scale (height above the clamp). Below 0: the clamped part of the
specimen (not modeled; the model is fixed at the clamp).}
\label{fig:valphoto}
\end{figure}
\fi

\subsection{Dataset and data splits}\label{sec:contents}

\paragraph{Response fields and time sampling.}
The full-field prediction targets are nodal displacement, von Mises stress, and equivalent plastic strain over 40 output frames of the transient simulation response. Stress and plastic strain are computed at five through-thickness integration points and averaged from element Gauss points to adjacent nodes separately for each
layer. This enables the representation of the through-thickness field variation associated with plastic bending during folding also in the surrogate model.

Because the different experimental setups have different initial kinetic energy and crash box wall thickness, process times vary from experiment to experiment. 
Therefore, each simulation is run to a design-dependent end time $T_{\mathrm{end}}$ (23.8--59.1\,ms), set per design so that every run
captures not only the peak crush, but also the elastic springback, and the arrest of the tube (Appendix~\ref{app:solver}). 
The peak shortening is typically reached at 45--75\,\% of $T_{\mathrm{end}}$ (median 60\,\%), and the remaining part of the frames show the arrested tube. 
The final frames were used as a reference for permanent deformation, the quantity measured in the tests. The dataset is released with 80 uniform-time output states per design, but the benchmark task uses every second state (40 frames).
The choice of this frame window has only a small influence on the reference results (\S\ref{sec:dsize}). For a further reduction of the data set and training time, and for studies of the crush phase alone, about 20\%  of the final frames can be cropped. 
The dataset contains the end time of every experiment design, and frame $k$ ($k=1,\ldots,40$) lies at the normalized
time $\tau=k/40$, i.e.\ at the physical time $\tau\,T_{\mathrm{end}}$. 
Therefore, equal frame indices correspond to equal fractions of the
design-dependent duration, not to equal physical time. 
The targeted surrogate modeling task is defined on this normalized time axis. 
Table~\ref{tab:dataset} summarizes the dataset.
A companion dataset with the same designs and splits on a 4\,mm mesh (6\,320 nodes) is also released. These simulations take less than
half the time at very competitive accuracy (Appendix~\ref{sec:mesh34}).

\paragraph{Design space and data splits.}\label{sec:splits}
The design or experiment space covers the nominal wall thicknesses $t=1.8$--2.5\,mm and impactor velocities $v_i=8.8$--15.5\,m/s. Across
the training designs, the final shortening ranges from 45\,mm (thick, slow corner) to 262\,mm (thin, fast corner), and on average
55\,\% of the shell elements exceed 5\,\% plastic strain (22--89\,\%). The data is divided into four sets with
the following roles (Appendix~\ref{app:protocol}, Figure~\ref{fig:doe}):
\begin{itemize}
    \item \textbf{Training set (132 designs).}
    The first 128 points of a scrambled Sobol sequence in $(t,v_i)$ and the four corners of the design box. The first 32, 64, and
    128 points are nested Latin hypercubes, to enable nested training subsets for data-scaling studies.
    \item \textbf{Validation set (27 designs).}
    The next 16 Sobol points and the eleven development tests of the experimental matrix
    were used to choose hyperparameters and checkpoints.
    \item \textbf{Independent test set A (24 designs).}
    The following 24 Sobol points are used for independent evaluation only.
    \item \textbf{Test set B (9 designs).}
    The simulations corresponding to the nine held-out experimental tests enable further comparisons of surrogate results with the simulations and experiments (\S\ref{sec:threeway}).
\end{itemize}
In the following sections the OpenRadioss simulations, not the physical experiment results, are used as the ground truth for all reported surrogate errors, except when explicitly stated otherwise.

\begin{table}[!htb]\centering\small
\caption{CrashBoxSim dataset summary \cite{crashboxdata}.}
\label{tab:dataset}
\resizebox{\textwidth}{!}{%
\begin{tabular}{@{}ll@{}}
\toprule
designs & 193: 132 training, 27 validation, 24 test A, 9 test B (experimental tests), 1 further test below the velocity range \\
design inputs & wall thickness 1.8--2.5\,mm; impact velocity 8.8--15.5\,m/s (tests: measured values) \\
mesh & fixed topology, 11\,232 nodes / 11\,124 four-node shells (3\,mm) \\
stored states & initial state + 80 uniform-time states per design; benchmark task: every second state (40 frames) \\
nodal fields & displacement and velocity (3 components) \\
shell fields & von Mises stress and equivalent plastic strain at 5 integration points \\
further data & crush history, design parameters, undeformed coordinates, connectivity \\
format and size & one NumPy \texttt{.npz} file per design; 9.8\,GB (3\,mm, initial state + 80 states) \\
simulation inputs & LS-DYNA-format decks for OpenRadioss, DoE generator, solver runner, assembly, end-time rule \\
simulation cost & 3\,mm: 709/1307/2541\,s; 4\,mm: 296/555/1153\,s (shortest/median/longest end time; 1 process $\times$ 2 threads) \\
evaluation & official evaluator (metrics of \S\ref{sec:metrics}), NumPy only \\
licenses & data and decks CC-BY-4.0; simulation and evaluation code Apache-2.0 \\
\bottomrule
\end{tabular}}
\end{table}

\subsection{Benchmark task and metrics}\label{sec:metrics}

The goal of the presented simulation model and the resulting data sets is to enable lightweight benchmarking of full-field surrogates on a small but challenging explicit dynamics problem with basic changes of the experimental setup (impact velocity) and the box design (wall thickness). The benchmark task is to predict, for a given case in the experimental design space, the displacement, von Mises stress, and equivalent plastic strain fields over the output frames. 
The undeformed mesh, wall thickness, and impact velocity are the only model inputs
(Table~\ref{tab:spec}). Methods can be trained on up to 132 training designs, and may use the 27 validation designs for model selection. The errors are reported on test A and test B. 
For each evaluated design $d$ and field $f$, the error at the final frame is
\begin{equation}
\mathrm{rel\mbox{-}}L^2(d,f)
= \frac{\lVert \hat u_f^{(d)} - u_f^{(d)} \rVert_F}{\lVert u_f^{(d)} \rVert_F},
\label{eq:rell2}
\end{equation}
with $\lVert\cdot\rVert_F$ over all nodes (and through-thickness channels where applicable). 
By default, the reported numbers are the means across the designs of a split. The median and the number of designs with a displacement error above 10\,\% are reported as well.
The displacement error uses the motion $u=x_T-x_0$, which also includes the (rigid) translation of the part of the tube above the fold front. 
For compatibility reasons, stress and plastic strain fields over the five integration point layer values are averaged through the thickness before the norm is taken (layer mean). 
This is a simplified approach to keep the numbers comparable with datasets and models that store a single value per element, such as the bumper example. However, this averaging hides part of the through-thickness variation in bending. 
The more physics-discriminating all-layer error, in which the five layers enter the norm without averaging, is reported as well.

Several scalar QoI-based criteria complement the field errors. The crush QoI is the relative error of the axial shortening at the final frame, $\delta=-\min_i \Delta z_i$. The maximum node error captures the largest per-node position error across a
design. Additionally, a kinematic energy error is included.
The energy taken from the impactor is estimated as its kinetic-energy loss, $E_{\mathrm{kin}}=E_0-\tfrac12 M v^2$ with $E_0=\tfrac12 M v_i^2$, 
where the velocity $v$ is reconstructed from the motion of the impacted end (a kinematic estimate, not the plastic dissipation). The corresponding error is the root-mean-square difference between the predicted
and the simulated $E_{\mathrm{kin}}$ over the shortening of the impacted end, up to the simulated arrest, expressed in \% of $E_0$.
The trajectory error applies Eq.~\eqref{eq:rell2} with the norm taken jointly over all nodes and all 40 output frames.

An evaluator is released with the dataset \cite{crashboxdata}, that implements the final-frame metrics and the trajectory error
without model-specific code. It scores predictions supplied as one file per design; the kinematic energy error and the diagnostics
of \S\ref{sec:validity} are not part of it.

Beyond the benchmark task defined above, the dataset also supports the prediction of the final state alone or of the full trajectory, of the fields and QoIs. 
The nested training subsets allow data-scaling studies. 
Because the simulation model, the deck generator, and the design of experiments are all released publicly, further designs, design parameters, and perturbed realizations can be added and simulated in minutes per case.

\section{CrashBoxNet and reference models}\label{sec:model}

\subsection{Problem formulation}\label{sec:formulation}

For a simulated rashbox experiment design with wall thickness $t$ and impact velocity $v_i$, the simulation maps the undeformed mesh, with nodes $\mathbf{x}^0_i$
($i=1,\ldots,N$; $N=11\,232$ on the 3\,mm mesh) to the response at the output
frames $\tau_k=k/T$, $k=1,\ldots,T$ ($T=40$). 
The outputs are: the nodal displacement $\mathbf{u}_{i,k}\in\mathbb{R}^3$, equivalent plastic strain $\bar{\boldsymbol{\varepsilon}}_{i,k}\in\mathbb{R}^G$ 
and the von Mises stress $\boldsymbol{\sigma}_{i,k}\in\mathbb{R}^G$
at the
$G=5$ through-thickness points (\S\ref{sec:contents}). 
The full-field surrogates approximate the operator
\begin{equation}
\mathcal{G}:\;\bigl(\{\mathbf{x}^0_i\}_{i=1}^{N},\,\mathbf{g}\bigr)\;\mapsto\;
\bigl\{\mathbf{u}_{i,k},\,\boldsymbol{\sigma}_{i,k},\,\bar{\boldsymbol{\varepsilon}}_{i,k}\bigr\}_{i\le N,\,k\le T},
\qquad \mathbf{g}=(t,v_i),
\label{eq:operator}
\end{equation}
learned from the training designs. 
In this learning problem, the two experimental design inputs are global, that is, the same for every node, while the geometry changes only slightly with $t$. The response is a whole trajectory with large
motion, implicitly also representing folding and self-contact. All models in this study predict the $T$ frames in one pass from the undeformed state (one-shot). 
This is unlike autoregressive simulators that predict a frame from the previous one and roll out \cite{gns,mgn}. 

\subsection{CrashBoxNet architecture}\label{app:arch}

\begin{figure}[tbp]\centering
\figorplaceholder{\textwidth}{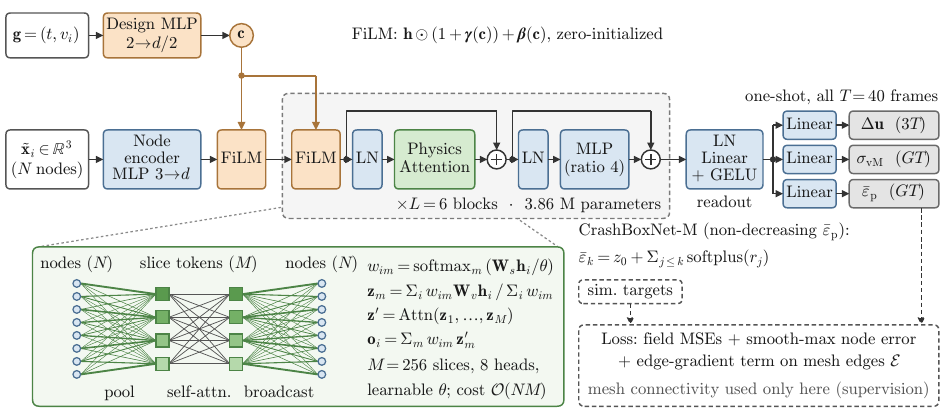}{CrashBoxNet architecture: encoder, FiLM conditioning, physics-attention blocks with inset, one-shot per-field heads, training-only loss.}
\caption{Architecture of CrashBoxNet. The centered and scaled undeformed coordinates $\tilde{\mathbf{x}}_i$ of the $N$ nodes are
encoded node by node, and the design inputs $\mathbf{g}=(t,v_i)$ are embedded into a conditioning vector $\mathbf{c}$ that modulates
the node features by zero-initialized FiLM layers after the encoder and at the start of each of the $L=6$ pre-norm residual blocks
(Eqs.~\eqref{eq:film} and~\eqref{eq:block}). Physics attention (inset, Eq.~\eqref{eq:pa}) softly assigns the nodes to $M=256$ learned
slice tokens, applies self-attention among the tokens, and broadcasts the result back with the same weights, at a cost linear in $N$.
Per-field linear heads predict the displacement, the von Mises stress, and the equivalent plastic strain for all $T=40$ frames at once
(Eq.~\eqref{eq:readout}); the mesh connectivity enters only the training loss, through the edge-gradient term (Eq.~\eqref{eq:grad}).}
\label{fig:arch}
\end{figure}

This work presents CrashBoxNet, a new neural network model for full-field surrogates as one of the baseline models for the dataset. 
It is a compact 3.86\,M parameter model, mainly assembled from established components (Figure~\ref{fig:arch}). 
All nodes are encoded separately and the node features are conditioned on the design. The network exchanges information between nodes using physics attention, and decodes each node's latent representation into its entire trajectory.

\paragraph{Encoding and design conditioning.}
The undeformed node coordinates of the initial mesh are centered per design and scaled by a single scalar from the training data ($\tilde{\mathbf{x}}_i$). 
The experiment design inputs (wall thickness and impact velocity) are standardized ($\tilde{\mathbf{g}}$). Then two-layer perceptrons (GELU) embed the coordinates into a node feature $\mathbf{h}_i\in\mathbb{R}^d$ and the design inputs into a design embedding $\mathbf{c}\in\mathbb{R}^{d/2}$. The design embedding modulates the node features using feature-wise linear modulation (FiLM) \cite{film}:
\begin{equation}
\mathbf{h}_i=\mathrm{FiLM}_{\mathbf{c}}\bigl(\phi_{\mathrm{enc}}(\tilde{\mathbf{x}}_i)\bigr),\qquad
\mathbf{c}=\phi_{g}(\tilde{\mathbf{g}}),\qquad
\mathrm{FiLM}_{\mathbf{c}}(\mathbf{h})=\mathbf{h}\odot\bigl(1+\boldsymbol{\gamma}(\mathbf{c})\bigr)+\boldsymbol{\beta}(\mathbf{c}),
\label{eq:film}
\end{equation}
where $\boldsymbol{\gamma}$ and $\boldsymbol{\beta}$ are linear in $\mathbf{c}$ and initialized at zero.
A FiLM layer with its own parameters also opens each backbone block, allowing the design to influence the node features throughout the network.

\paragraph{Physics-attention backbone.}
$L=6$ blocks follow the pre-normalized Transolver layout \cite{transolver}:
\begin{equation}
\mathbf{h}\leftarrow\mathrm{FiLM}^{(\ell)}_{\mathbf{c}}(\mathbf{h}),\qquad
\mathbf{h}\leftarrow\mathbf{h}+\mathrm{PA}\bigl(\mathrm{LN}(\mathbf{h})\bigr),\qquad
\mathbf{h}\leftarrow\mathbf{h}+\mathrm{MLP}\bigl(\mathrm{LN}(\mathbf{h})\bigr),\qquad \ell=1,\ldots,L,
\label{eq:block}
\end{equation}
with layer normalization (LN) and a two-layer perceptron (MLP, hidden width $4d$). 
The physics attention (PA) enables the exchange of information
between the nodes through the $M=256$ learned slices. 
In each of the $H=8$ heads, every node is softly assigned to the slices, and the slices
are pooled into tokens. 
The tokens attend to each other, and then the results are broadcast back to the nodes with the same weights:
\begin{equation}
w_{im}=\operatorname*{softmax}_{m}\Bigl(\frac{(\mathbf{W}_s\mathbf{h}_i)_m}{\theta}\Bigr),\quad
\mathbf{z}_m=\frac{\sum_i w_{im}\,\mathbf{W}_v\mathbf{h}_i}{\sum_i w_{im}},\quad
\mathbf{z}'=\mathrm{Attn}(\mathbf{z}),\quad
\mathrm{PA}(\mathbf{h})_i=\mathbf{W}_o\sum_m w_{im}\,\mathbf{z}'_m.
\label{eq:pa}
\end{equation}
Here $\theta$ is a learnable temperature per head. And $\mathrm{Attn}$ is scaled dot-product self-attention \cite{vaswani} among the $M$ tokens (the head index is omitted). 
The slices are not fixed in advance geometric or mesh regions but soft groupings of nodes that are learned during training. 
The cost is of order $NHMd+M^2d$, linear in the number of nodes and independent of the mesh connectivity. Unlike the original Transolver, the slice logits of all heads are computed from the full-width ($d=160$) node feature
(Appendix~\ref{app:archdetail}). 

\paragraph{One-shot trajectory readout.}
After the final layer normalization, a shared trunk (one linear layer with GELU) maps each node's latent to $\mathbf{r}_i$. 
This feeds one linear head per field, each predicting all $T$ frames at once (biases omitted):
\begin{equation}
\Delta\hat{\mathbf{u}}_{i,1:T}=\mathbf{W}_{u}\mathbf{r}_i,\qquad
\hat{\boldsymbol{\sigma}}_{i,1:T}=\mathbf{W}_{\sigma}\mathbf{r}_i,\qquad
\hat{\bar{\boldsymbol{\varepsilon}}}_{i,1:T}=\mathbf{W}_{\varepsilon}\mathbf{r}_i,
\label{eq:readout}
\end{equation}
with $3T$, $GT$, and $GT$ outputs, respectively.
The displacement head predicts the motion relative to the undeformed coordinates, which separates the known initial geometry from the motion and deformations to be learned. 
The resulting readout is one-shot (no predicted frame is fed back) and frame-independent. 
All the frames share the backbone and trunk representation and are trained jointly, while each frame is decoded by its
own rows of the heads. 
The temporal output coherence is not imposed by the architecture, but it has to emerge from the shared representation, based on the training data. 
Therefore, temporal consistency aspects are also examined with the additional trajectory diagnostics of \S\ref{sec:validity}. 

\subsection{Training objective}\label{sec:objective}

Each field is normalized to unit variance with training-data statistics (one scale for the three displacement components), and the
objective function combines the field errors with two terms that address specific identified weaknesses of node-wise regression:
\begin{equation}
\mathcal{L}
=
\frac{1}{3}
\sum_{f\in\{\mathrm{disp},\,\sigma_{\mathrm{vM}},\,\bar\varepsilon_p\}}
\mathrm{MSE}(\hat u_f,u_f)
+
w_{\max}\,\mathcal{L}_{\mathrm{node}}
+
w_{\mathrm{grad}}\,\mathcal{L}_{\mathrm{grad}},
\label{eq:loss}
\end{equation}
\begin{equation}
\mathcal{L}_{\mathrm{node}}
=
\frac{1}{\beta}
\log\!\left(
\frac{1}{N}\sum_{i=1}^{N}\exp(\beta e_i)
\right),
\qquad
e_i=
\frac{1}{3T}
\sum_{k,c}
\left(
\hat u^{\mathrm{disp}}_{i,k,c}
-
u^{\mathrm{disp}}_{i,k,c}
\right)^2 ,
\label{eq:nodepen}
\end{equation}
\begin{equation}
\mathcal{L}_{\mathrm{grad}}
=
\frac{1}{3\,T\,|\mathcal{E}|}\sum_{(i,j)\in\mathcal{E}}\sum_{k,c}
\Big[\big(\hat u^{\mathrm{disp}}_{i,k,c}-\hat u^{\mathrm{disp}}_{j,k,c}\big)-\big(u^{\mathrm{disp}}_{i,k,c}-u^{\mathrm{disp}}_{j,k,c}\big)\Big]^2 .
\label{eq:grad}
\end{equation} 
Here $\hat u_f$ and $u_f$ are predictions and targets in normalized units. Index $k$ runs over the $T$ frames, $c$ over the three
displacement components. 
And $\mathcal{E}$ is the set of element edges. The field errors average over nodes, frames, and channels and
receive equal weights. 
In physical units the squared errors are weighted inversely by the training-data variance of each field, such that
the loss does not depend on the choice of units. The node-error penalty is the smoothed maximum (log-mean-exp) of the per-node
displacement errors $e_i$ over the whole trajectory. 
With the sharpness $\beta$, it shifts weight to the nodes whose trajectories are hard
to predict. 
Such nodes are typically those in the folds. 
The gradient term compares displacement differences along the element edges with those of the simulation training data. 
This is the only place where the mesh connectivity enters the training. 
The network itself is
connectivity-free, and the edges act as supervision. Because the gradient term compares differences, it does not penalize the folds themselves, but it
suppresses node-to-node ripples that the field error norms hardly register (\S\ref{sec:validity}). 
Besides the loss weight, it adds no parameters and no measurable training time. 
The weights are $w_{\max}=1$, $\beta=10$, and $w_{\mathrm{grad}}=100$, the last chosen based on a screen on the validation designs (Appendix~\ref{app:tune}). The contributions of the components are analyzed in \S\ref{sec:components}. No data augmentation was used. Besides this default baseline model, two additional derived variants are also considered and investigated. Both variants use the training recipe of
CrashBoxNet without further tuning.

\subsection{Variants}\label{sec:variants}

\paragraph{CrashBoxNet-M.}\label{sec:mono}
The equivalent plastic strain is an accumulated quantity that, when modeled properly, cannot decrease, regardless of the loading path. This is not necessarily the case in full-field surrogate results by default. The variant CrashBoxNet-M differs from CrashBoxNet only in how it handles the readout of the plastic strain. It predicts non-negative increments from frame to frame and accumulates them, ensuring that the predicted plastic strain is non-decreasing by construction.
For every node and
through-thickness point, its head outputs one value $r_k$ per frame, and
\begin{equation}
\hat{\bar\varepsilon}_k=z_0+\sum_{j\le k}\operatorname{softplus}(r_j)
\label{eq:mono}
\end{equation}
in normalized units, where $z_0$ is the normalized value of zero plastic strain. This constraint comes at no cost in parameters.

\paragraph{CrashBoxNet-ST.}\label{sec:stdecoder}
Because crash trajectories are inherently temporal, also a variant called CrashBoxNet-ST (Space Time) is considered. This ST variant uses a readout which couples the output frames.
A gated space-time decoder, inspired by divided space-time attention \cite{timesformer}, adds a correction to the frame-independent
readout. 
Temporal attention among a small set of slice tokens gives a correction in twelve smooth temporal modes, added through one
gate per field that is initialized at zero, so that the variant starts as CrashBoxNet (Appendix~\ref{app:archdetail}). 
To approximately match model size, the backbone width is reduced to 128. The resulting model has 3.94 million parameters, just 2\% more than the default model.

\subsection{Reference models and experimental protocol}\label{sec:refmodels}

\paragraph{GeoTransolver.}
The external PhysicsNeMo GeoTransolver crash surrogate \cite{physicsnemo,geotransolver} is evaluated in a configuration based on its public crash example. This model extends the Transolver physics-attention backbone with persistent multi-scale geometric context (\S\ref{sec:related}). Like Transolver, GeoTransolver predicts all output frames in a single pass. 
The position output is added to the
undeformed coordinates and trained against the nodal positions, both centered and scaled per coordinate, so that it learns the motion scaled per axis. 
GeoTransolver has a total of 7.28\,M parameters and is trained using the Adam optimizer and a cosine learning rate schedule (starting learning rate of $4\times10^{-4}$, selected using the protocol described below). Its one-shot head outputs the three positions and five layer values of stress and plastic strain per node and frame. It is trained with an unweighted mean-squared error loss over all channels, following the PhysicsNeMo crash example. 
The model's predictions are evaluated using the per-field metrics of \S\ref{sec:metrics}.

\paragraph{DeepONet.}\label{sec:headtohead}
To compare against a simpler non-Transolver approach, a size-matched (3.96\,M parameters) branch-trunk DeepONet model \cite{deeponet} was implemented and evaluated on the same data, same residual motion target and same metrics as the other models (see Appendix~\ref{app:hyper}). The DeepONet model uses its own dropout-regularized training recipe with validation set checkpointing and 400k training steps, the latter having been determined via a hyperparameter screen (see Appendix~\ref{app:tune}).

\paragraph{POD--GP.}\label{sec:pod} Classical baselines are easily left out of full-field surrogate studies for dynamic crash. Besides a nearest-design sanity check, this study therefore includes a POD--GP approach as a classical interpolation baseline. 
Each field is treated as one space--time vector over all 40 output
frames, reduced by snapshot POD \cite{sirovich1987} on the training designs. 
Each POD coefficient is then interpolated over the normalized design inputs using a Gaussian process with an anisotropic squared-exponential kernel and a noise term, with hyperparameters determined by maximum marginal likelihood \cite{sacks1989}. Mode numbers from $\{2,4,8,16,32,64,96,128\}$ were compared by the trajectory error of each field on the validation designs; the error decreases up to 64 modes and changes by less than 0.02 points beyond, so 64 modes are used for every field. This model is deterministic and is fitted on a CPU, in about 2\,min on a laptop (Appendix~\ref{sec:cost}).

\paragraph{Experimental protocol.}\label{sec:setup}
The architectures and training objectives are taken as given, except for the weight of CrashBoxNet's gradient term, which was chosen in a separate screen on the validation designs (Appendix~\ref{app:tune}). 
The experimental protocol tunes the optimization settings of CrashBoxNet and GeoTransolver using the same number of runs: for each model, screening runs using three reference seeds and five variants of learning rate and batch size for 500 epochs, and performance is compared on the validation designs.
A variant replaces the reference setting if it is better by a clear margin
relative to the spread of the reference seeds (Appendix~\ref{app:tune}). 
The screens retained the reference settings for
CrashBoxNet (learning rate $10^{-3}$, batch size 2) and selected a four-fold learning rate for GeoTransolver. 
The additional models CrashBoxNet-ST and CrashBoxNet-M use the recipe of CrashBoxNet, without additional screening or tuning. 
The final transformer models are trained for 2000 epochs with
three seeds each and evaluated at their final epoch. 
Optimizer family and weight averaging are treated as pipeline properties: CrashBoxNet trains with AdamW and evaluates exponential-moving-average (EMA) weights, while GeoTransolver uses Adam without EMA. Tables report the mean $\pm$ standard deviation over the training seeds on each fixed evaluation split. The full experimental protocol is detailed in Appendix~\ref{app:protocol}.

\newcommand{\meshfourbody}{%
The surrogate study was repeated on the 4\,mm mesh version of the dataset: the same 193
designs and splits on 6\,320 instead of 11\,232 nodes. 
A simulation takes about 5 to 19\,min instead of 12 to 42\,min, and the
simulation model agrees with the 21 tests about as well as on the 3\,mm mesh (mean error 6.8 against 7.6\,\%,
Table~\ref{tab:valid21}). The screens were repeated in the same way; they selected an eight-fold learning rate for GeoTransolver; CrashBoxNet and CrashBoxNet-ST use the recipe and the weight of the
gradient term selected on the 3\,mm mesh, DeepONet uses its 3\,mm recipe, and POD--GP is refitted.

On test A the overall picture is the same as on the 3\,mm mesh (Table~\ref{tab:mesh34}): the networks have somewhat lower
displacement and stress errors on the coarser mesh, and the models of Table~\ref{tab:scorecard} keep their order in these means. The designs with the largest errors, however, are not the same on the two meshes, as the test-B means show.

The cost of CrashBoxNet falls with the number of nodes, whereas the training time of GeoTransolver hardly changes: CrashBoxNet
trains about 1.5 times faster than GeoTransolver on the 4\,mm mesh and about 1.2 times on the 3\,mm mesh, and it predicts a full
trajectory faster at equal precision (Appendix~\ref{sec:cost}).

\begin{table}[htbp]\centering\small
\caption{Final surrogates on the 3\,mm (benchmark) and 4\,mm meshes: displacement and stress (layer mean) \relL{} in \%, mean $\pm$ sd over three
seeds (POD--GP deterministic).}
\label{tab:mesh34}
\setlength{\tabcolsep}{3.5pt}\footnotesize
\resizebox{\textwidth}{!}{%
\begin{tabular}{lcccccc}
\toprule
 & \multicolumn{4}{c}{test A (24)} & \multicolumn{2}{c}{test B (9), displacement} \\
\cmidrule(lr){2-5}\cmidrule(lr){6-7}
model & disp 3\,mm & disp 4\,mm & stress 3\,mm & stress 4\,mm & 3\,mm & 4\,mm \\
\midrule
CrashBoxNet & 3.70 $\pm$ 0.14 & 2.94 $\pm$ 0.40 & 9.64 $\pm$ 0.29 & 8.88 $\pm$ 0.27 & 13.71 $\pm$ 0.04 & 1.48 $\pm$ 0.13 \\
CrashBoxNet-ST & 4.06 $\pm$ 0.27 & 2.56 $\pm$ 0.33 & 10.10 $\pm$ 0.21 & 8.83 $\pm$ 0.27 & 13.68 $\pm$ 0.07 & 1.65 $\pm$ 0.10 \\
GeoTransolver & 5.45 $\pm$ 0.71 & 3.97 $\pm$ 0.53 & 12.52 $\pm$ 0.51 & 11.53 $\pm$ 0.47 & 13.80 $\pm$ 0.16 & 1.74 $\pm$ 0.17 \\
DeepONet & 5.94 $\pm$ 0.18 & 4.71 $\pm$ 0.15 & 10.70 $\pm$ 0.14 & 9.59 $\pm$ 0.07 & 14.22 $\pm$ 0.72 & 3.24 $\pm$ 0.19 \\
POD--GP & 6.14 & 7.26 & 10.73 & 10.28 & 13.81 & 8.06 \\
\bottomrule
\end{tabular}}
\end{table}
}

\section{Study results}\label{sec:results}

\subsection{Scorecard and main observations}\label{sec:freshtest}

\begin{figure}[htbp]\centering
\figorplaceholder{0.8\textwidth}{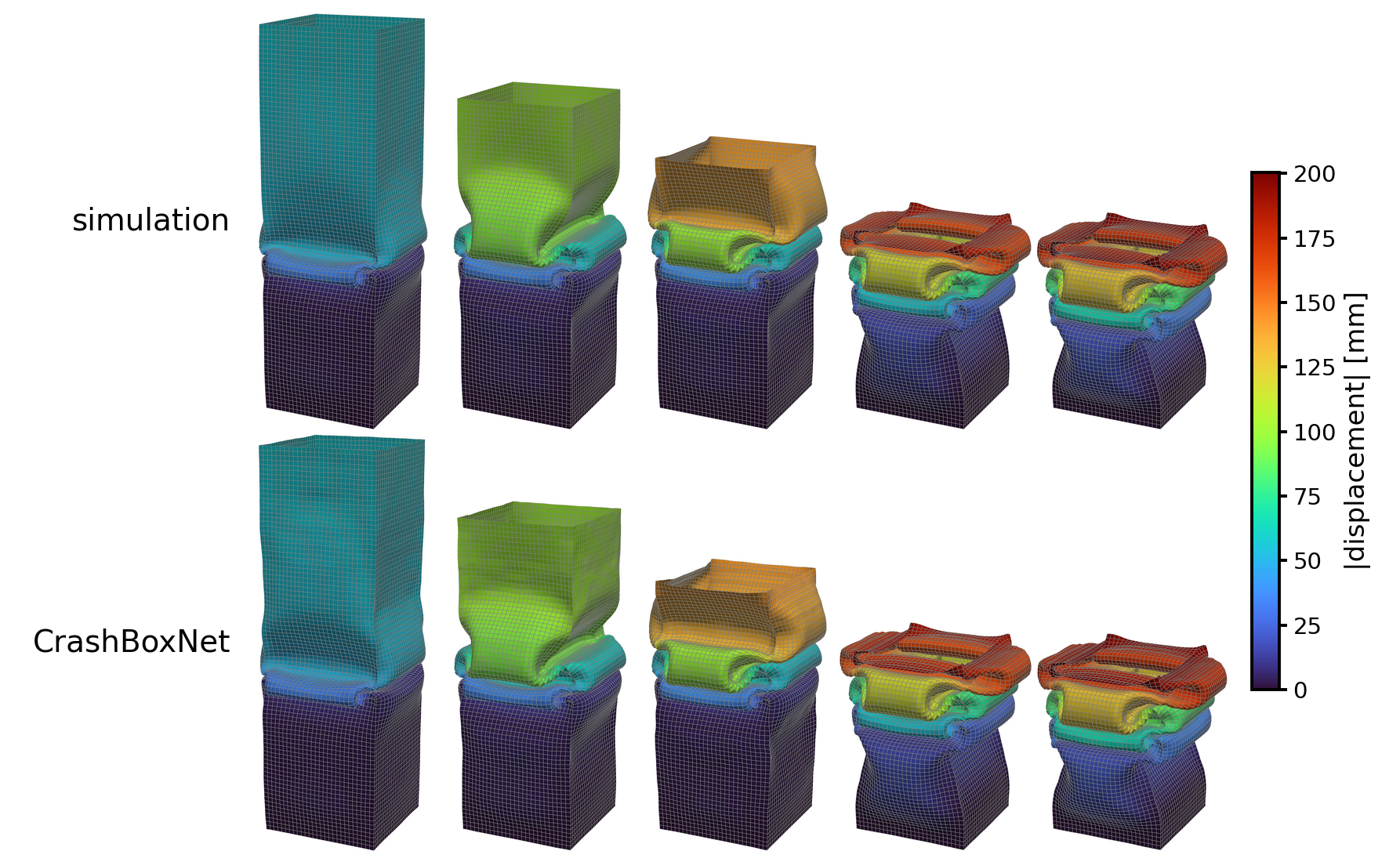}{Progressive crush of a validation design at five normalized times: simulation (top) vs CrashBoxNet seed 0 (bottom), colored by $|$displacement$|$.}
\caption{Progressive crush of a high-velocity validation design ($t{=}2.05$\,mm, $v_i{=}14.4$\,m/s, 200\,mm shortening) at the normalized times $\tau=0.1$, 0.2, 0.3, 0.5, and 1 (left to right): simulation (top) vs CrashBoxNet,
seed 0 (bottom), on the deformed mesh, colored by $|$displacement$|$. The fold front and successive lobes are reproduced stage by stage; the entire 40-frame history is generated in one forward pass.}
\label{fig:strip}
\end{figure}

The models and baselines were trained and evaluated on the dataset. 
Table~\ref{tab:scorecard} summarizes the reference results for test A. The seed spreads and results for the other splits are reported in Appendix~\ref{app:addres}. The individual components and two variants of CrashBoxNet are evaluated in \S\ref{sec:components}. As an example, Figure~\ref{fig:strip} shows a predicted crush sequence comparison.

Three main observations stand out.
First, no single model outperforms all others on every criterion. 
Of the four models evaluated, CrashBoxNet has the lowest mean errors for displacement, stress, and plastic strain fields. 
GeoTransolver gives the smallest error for kinematic energy, while POD--GP, without any constraint, is the most consistent over time (\S\ref{sec:validity}). 
Note that for displacement, the mean errors are several times larger than the median errors because some designs have large errors.  
The two transformer models are practically equal in the median (1.10 and 1.12\,\%) but differ by 1.8 points in the mean. 
In a pairwise comparison over the 24 designs, CrashBoxNet has a lower displacement error than GeoTransolver on 16 and a lower stress error on 22
(Table~\ref{tab:paired}). Thus, which model performs better depends on both the criterion and the statistical measure being considered.

\begin{figure}[htbp]\centering
\figorplaceholder{0.8\textwidth}{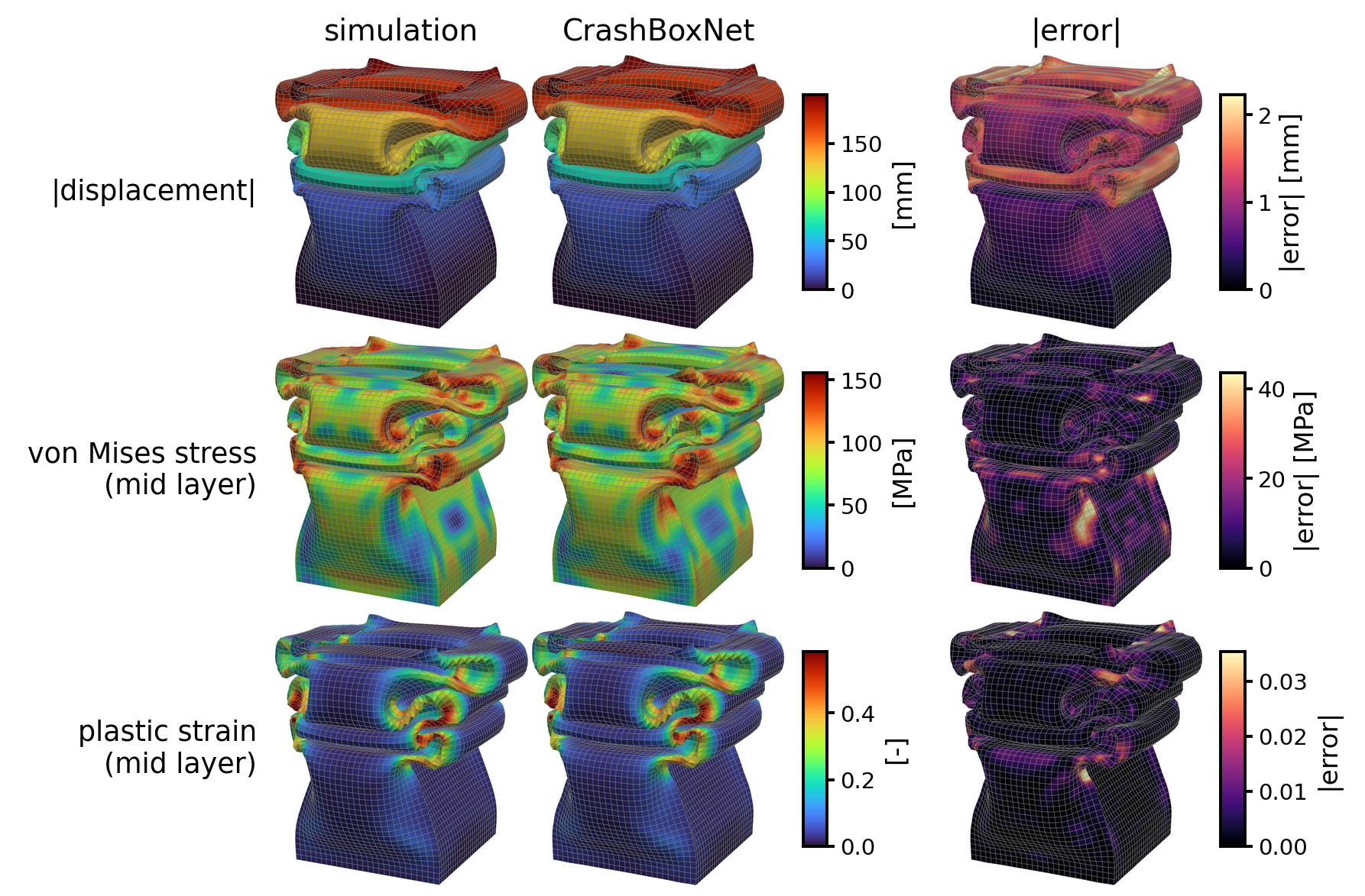}{Final-frame fields for a severe test-A design: simulation vs CrashBoxNet vs absolute error; $|$displacement$|$, mid-layer von Mises stress, mid-layer plastic strain.}
\caption{Final-frame fields for a severe test-A design ($t{=}1.83$\,mm, $v_i{=}12.5$\,m/s, 202\,mm shortening): simulation vs CrashBoxNet (seed 0) vs absolute error, on the deformed
mesh, for $|$displacement$|$ (top), mid-layer von Mises stress (middle), and
mid-layer equivalent plastic strain (bottom).}
\label{fig:fields}
\end{figure}

Second, the QoI kinematics are predicted more accurately than the local fields. The transformer models predict the crush shortening
within 1\,\% and the final displacement field within 3.7--5.5\,\% on average, whereas the mean stress and plastic-strain field errors are 7--13\,\% for every model (Figure~\ref{fig:fields} shows these fields for a severe test-A design). 
As a comparison, taking the fields of the nearest training design (which is never farther than 7\,\% of the design-box range) gives errors of 8.1, 12.1, and 11.2\,\% for displacement, stress, and plastic strain. 

Third, the classical model is competitive. POD--GP, fitted on a CPU, is within 1.1--2.4 points of the best network in the field
errors and ahead of some of the networks in stress and plastic strain.

\begin{table}[htbp]\centering\small
\caption{Scorecard on the 24 test-A designs: mean over three seeds (POD--GP: deterministic) for each criterion of \S\ref{sec:metrics}
(\relL{} in \%, final frame unless stated; stress = von Mises, strain = equivalent plastic strain; penetration: maximum over the
designs; fold distance: minimum; roughness error: relative, \S\ref{sec:validity}). Seed spreads, the other splits, and the variants: Tables~\ref{tab:freshtest} and~\ref{tab:components}. Cost on the 3\,mm mesh:
networks on one NVIDIA RTX 3090 GPU (final training budget; prediction of one full trajectory, batch 1, compiled, each model in its default precision); POD--GP on a
laptop CPU (Intel Core i5-1245U, 2 threads; fit of the three fields including the choice of the number of modes);
Appendix~\ref{sec:cost}.}
\label{tab:scorecard}
\setlength{\tabcolsep}{5pt}\footnotesize
\begin{tabular}{llcccc}
\toprule
 &  & \colhead{CrashBox-\\Net} & \colhead{Geo-\\Transolver} & \colhead{Deep-\\ONet} & \colhead{POD--\\GP} \\
\midrule
global & displacement (motion), mean [\%] & 3.70 & 5.45 & 5.94 & 6.14 \\
 & displacement, median [\%] & 1.10 & 1.12 & 2.36 & 1.99 \\
 & displacement, all frames [\%] & 3.95 & 5.51 & 6.20 & 6.13 \\
 & designs above 10\,\% & 2.0 & 3.7 & 4.3 & 5 \\
 & crush QoI [\%] & 0.62 & 0.72 & 1.67 & 1.86 \\
 & kinematic energy [\% of $E_0$] & 2.45 & 1.62 & 4.71 & 2.15 \\
 & max node error [mm] & 6.3 & 8.8 & 9.8 & 8.7 \\
\midrule
local & stress, layer mean [\%] & 9.64 & 12.52 & 10.70 & 10.73 \\
 & stress, all layers [\%] & 13.76 & 17.85 & 15.11 & 14.46 \\
 & strain, layer mean [\%] & 7.07 & 9.34 & 9.62 & 9.31 \\
 & strain, all layers [\%] & 7.80 & 10.05 & 10.43 & 9.67 \\
\midrule
consistency & decreased strain [\% of final] & 9.3 & 9.8 & 17.3 & 2.6 \\
 & max.\ penetration [mm] & 0.98 & 1.86 & 6.52 & 0.00 \\
 & min.\ fold distance [mm] (sim.\ 1.81) & 0.17 & 0.10 & 0.15 & 0.53 \\
 & roughness error at $\tau=0.1$ & 0.38 & 0.56 & 1.59 & 0.04 \\
\midrule
cost & parameters [M] & 3.86 & 7.28 & 3.96 & --- \\
 & training / fit & 1.8\,h & 2.1\,h & 1.4\,h & 2.0\,min \\
 & prediction of one design & 7.0\,ms & 31.8\,ms & 36.6\,ms & 0.57\,s \\
\bottomrule
\end{tabular}
\end{table}

\subsection{Trajectory consistency and roughness}\label{sec:validity}

To complement the endpoint final-frame evaluation, three additional diagnostics are applied to the predicted trajectories: decreases in plastic strain
over time (which never occur in the simulation); penetration of the rigid base plane; and the smallest distance between the nodes of
different folds (definitions in Appendix~\ref{app:addres}). 
The neural models of Table~\ref{tab:scorecard} show such inconsistencies on
every split. 
On test A, the resulting plastic strain predictions decrease in total by about
9--17\,\% of the final strain, penetration of the base plane reaches 1--7\,mm, and their folds approach to about 0.1--0.2\,mm. 
POD--GP natively demonstrates much greater consistency over time and does not penetrate the base plane on test A, but its folds still come closer together than in the simulation. 
A readout that removes the decreases of the plastic strain by construction is examined in \S\ref{sec:components}. The setup and evaluation criteria of this study thus showed that considerable geometric and temporal inconsistencies can coexist with relatively accurate final-state fields.

\paragraph{Roughness.}
A further diagnostic is related to the displacement field and does not obviously appear in the error norms. 
The roughness of a displacement field is
taken as the displacement of a node minus the mean of its edge neighbors. 
The corresponding roughness error of a prediction is the
root-mean-square difference between its roughness and that of the simulation, relative to the root-mean-square roughness of the
simulation, per design; reported is its median over the designs of a split. 
Relative to the simulation's roughness, the error is most significant early in the crush (Appendix~\ref{app:roughness}). The
final-frame displacement error hardly shows it: for the design of Figure~\ref{fig:roughness}, the errors with and without the
gradient term are 1.1 and 1.3\,\%, while the ripples are clearly visible at $\tau=0.1$. At $\tau=0.1$ on test A, the roughness error of the networks is 0.38--1.59, against 0.04 for POD--GP (Table~\ref{tab:scorecard}). This indicates that a readout treating each node independently can produce a rippling effect from node to node, even while maintaining low error norms. CrashBoxNet mitigates this by coupling neighboring nodes through the gradient term in its objective (\S\ref{sec:components}).

\subsection{Components and variants of the baseline}\label{sec:components}

CrashBoxNet is the reference configuration of this study; each variant changes one element of it. 
\emph{Component ablation.} At a shorter budget (500 epochs, three seeds, validation designs; Table~\ref{tab:ablation}), each element of
the recipe was removed or replaced in turn. The clearest effects come from the field normalization and the gradient term: normalizing
the displacement per coordinate instead of per field raises the stress and plastic-strain errors from 8.35 to 10.13\,\% and from 5.30
to 7.22\,\%, and removing the gradient term raises the median displacement error from 0.82 to 1.36\,\% (mean 2.25 to 3.23\,\%) and
the roughness error about fourfold (Table~\ref{tab:wgrad}). Applying FiLM only after the input embedding, instead of in every block,
raises the plastic-strain error to 6.23\,\% and the stress error to 8.72\,\%. Without the node-error penalty the median displacement
error rises to 0.99\,\%, while the mean errors change by about the seed spread; predicting absolute positions instead of the motion
has no clear effect. Table~\ref{tab:components} then compares CrashBoxNet with a model trained without the gradient term and with its
two variants at the full training budget on test A.

\emph{Gradient term.} Without the gradient term the errors of the fields are nearly the same: the displacement error is higher on 21
of the 24 designs, by about 0.3 points for a typical design, and stress and plastic strain do not differ beyond the seed spread. 
However, the roughness error is four times larger (1.56 compared to 0.38; Appendix~\ref{app:roughness}), and the base penetration is three times deeper. The roughness error exhibits a similar decrease on the 4\,mm mesh and with the space-time decoder (Table~\ref{tab:gradsettings}). Notably, the term introduces no additional parameters and has no measurable impact on training time.

\emph{Space-time decoder (CrashBoxNet-ST).} The decoder offers no consistent improvement. Its mean errors are slightly higher than those of CrashBoxNet, it has the lower displacement error on 12 of the 24 designs, and its plastic strain decreases in more steps. This variant is reported as a negative result for completeness. 

\emph{Monotone plastic-strain readout (CrashBoxNet-M).} In this variant, the readout eliminates decreases in the plastic strain by construction. Its field errors do not differ from those of CrashBoxNet beyond the seed spread (it has the lower error on 11, 14, and 7 of the 24 designs in displacement, stress, and plastic strain, respectively). Base penetration and fold proximity remain unaffected. The variant, examined on the 3\,mm mesh, is the natural choice when a non-decreasing plastic strain matters.
For comparability with the other models, which do not constrain the plastic strain, CrashBoxNet remains the main baseline of this study.  

\begin{table}[htbp]\centering\small
\caption{CrashBoxNet, a model trained without the gradient term, and the two variants on test A (2000 epochs, mean $\pm$ sd over three seeds;
\relL{} in \%, final frame; roughness error at $\tau=0.1$).}
\label{tab:components}
\setlength{\tabcolsep}{4pt}\footnotesize
\begin{tabular}{lcccc}
\toprule
 & CrashBoxNet & \colhead{without the\\gradient term} & \colhead{CrashBoxNet-M\\(monotone readout)} & \colhead{CrashBoxNet-ST\\(space-time decoder)} \\
\midrule
displacement, mean [\%] & 3.70 $\pm$ 0.14 & 3.90 $\pm$ 0.48 & 3.43 $\pm$ 0.30 & 4.06 $\pm$ 0.27 \\
displacement, median [\%] & 1.10 $\pm$ 0.05 & 1.36 $\pm$ 0.10 & 1.07 $\pm$ 0.11 & 1.07 $\pm$ 0.11 \\
stress, layer mean [\%] & 9.64 $\pm$ 0.29 & 9.54 $\pm$ 0.27 & 9.50 $\pm$ 0.37 & 10.10 $\pm$ 0.21 \\
strain, layer mean [\%] & 7.07 $\pm$ 0.31 & 7.04 $\pm$ 0.37 & 7.05 $\pm$ 0.49 & 7.65 $\pm$ 0.45 \\
roughness error (relative) & 0.38 $\pm$ 0.01 & 1.56 $\pm$ 0.17 & 0.36 $\pm$ 0.01 & 0.39 $\pm$ 0.01 \\
max.\ penetration [mm] & 0.98 $\pm$ 0.03 & 2.95 $\pm$ 0.43 & 1.02 $\pm$ 0.20 & 1.90 $\pm$ 0.56 \\
decreased strain [\% of final] & 9.3 $\pm$ 0.4 & 8.5 $\pm$ 0.8 & 0 & 11.6 $\pm$ 0.7 \\
\bottomrule
\end{tabular}
\end{table}

\subsection{Comparison with experiments}\label{sec:threeway}
The test-B designs correspond to physical experiments, which makes it also possible to compare the surrogate models with both the experimental measurements and the simulations. For these test-B experiments, all surrogate models reproduce the simulated shortening of the impacted end with an average error of 1.0--2.0\,\%. Their errors relative to the measured permanent displacement are 9.0--9.6\,\%. These values are similar to the crush error of the underlying simulation model itself, which is 9.1\,\% (Appendix~\ref{app:addres}). Nevertheless, the models still have considerable errors relative to the simulated full-field responses, for which no experimental data were available for a direct comparison. The mean displacement errors on test B (about 14\,\% for all models) are dominated by two of the nine designs, whose folds develop toward the opposite end from those of their nearest training designs; the medians are 2.4--4.8\,\% (Appendix~\ref{app:addres}). On the 4\,mm mesh the same two designs fold like their neighbors and are predicted well, an example of the branching discussed in \S\ref{sec:discussion}. 

\subsection{Sensitivity of the reference to small imperfections}\label{sec:refsens}

Each design has one deterministic reference simulation. To see how much this reference depends on details below the resolution of
the model, the 24 test-A designs were simulated again with a small random out-of-flatness added to the unchanged model, with
peaks from 0.001\,mm to the measured bound of 0.04\,mm and three random fields per peak, on both meshes (Appendix~\ref{app:refsens}).
The change in the final displacement field grows steadily with the peak height. At 0.001\,mm, the median change is 0.6--0.8\,\%, which is about 30--50 times larger than the solver repeatability measured by the control runs (Appendix~\ref{app:refsens}). At 0.04\,mm, the median change increases to 24--30\,\%, with practically the same values on the 3 and 4\,mm meshes. The folded zone moves spatially for a few designs at 0.001\,mm perturbations and in about two-thirds of them at 0.04\,mm.  
On the 3\,mm mesh, the mean change in the displacement field is already about as large as the surrogate errors at 0.001\,mm. From 0.004\,mm, it exceeds the surrogate errors on both meshes. From this level on, all models score similarly against the perturbed references, within about a point of each other on the 3\,mm mesh (Figure~\ref{fig:refsens}). 

In contrast, the crush shortening QoI changes only by about 4\,\% in the median at 0.04\,mm, which is on the order of the repeatability of the tests. While in the crashworthiness application field, repeatability and robustness have conventionally been expressed in terms of QoI, the presented study results indicate that for full-field responses and their surrogates, addressing and quantifying repeatability seems to be an important open challenge. 

\subsection{Further studies}\label{sec:dsize}

Further studies with the same models are reported in the appendices; their main observations are the following.

\emph{Training-set size and training length} (Appendix~\ref{app:dsize}). With the nested subsets of 36 and 68 training designs,
the validation errors and the test-A medians decrease steadily with the number of designs, whereas the test-A means respond less regularly for GeoTransolver. 
Different models can have different data needs and sensitivity.  
For training length, after about 1000 epochs the test-A errors of CrashBoxNet no longer improve much, whereas the
stress error of GeoTransolver keeps decreasing slightly up to 4000 epochs and its test-A mean displacement error does not. The relative training
budget or effort is therefore another factor on which a comparison depends.

\emph{Frame window} (Appendix~\ref{app:framewindow}). Retraining the models on 32, 64, or 80 frames instead of 40 changes the mean
displacement errors on test A by about 0.7 points at most, of the order of the spread between training seeds, and the stress and
plastic-strain errors by less than one point (all models scored at the same instants, up to $\tau=0.8$).
For the presented dataset and models, the arrest phase at the end of the process thus has only a small influence and can be cropped to reduce the training data. Similarly, a lower output frame rate can be used if training resources are limited. 

\emph{Coarser mesh} (Appendix~\ref{sec:mesh34}). On the 4\,mm version of the dataset, the overall picture on test A is the same and
CrashBoxNet trains and predicts faster, but the designs with the largest errors are not the same as on the 3\,mm mesh.
\ifbumper

\emph{Second example} (Appendix~\ref{app:bumper}). 
To see whether the presented CrashBoxNet model carries over to another problem, it was applied to the external bumper-beam example that is used in PhysicsNeMo for GeoTransolver \cite{physicsnemo,bumperdata, altairbumper}. In this model, a bumper beam is subjected to a lateral pole impact, resulting in milder and more localized deformations compared to those in the CrashBox study presented here. CrashBoxNet with its unchanged tube recipe is compared with GeoTransolver on its native example. It reached equal or lower mean errors than GeoTransolver with the recipe shipped for that example, with one fifth of the training epochs and a clearly shorter training time.

\fi

\section{Discussion, scope and limitations}\label{sec:discussion}

\paragraph{Scope and limitations.}
The dataset is deliberately kept small: one geometry, a fixed mesh with two design parameters.  
Scalability to larger, more complex meshes, varying geometry, and higher-dimensional design spaces must be established separately. 
The ground truth is a deterministic OpenRadioss simulation, one realization per design. It reproduces the 21 tests with a mean error of 7.6\,\%. 
The nodal displacements, stress and plastic-strain fields are mesh-dependent targets. The compared pipelines differ in several modeling and training choices (\S\ref{sec:setup}), so the comparisons do not isolate the causes of the differences
between them (see Table~\ref{tab:ablation}, and Table~\ref{tab:epochs}). 
The reported spreads are over training seeds, and paired comparisons over the designs are given for test A (Table~\ref{tab:paired}). Apart from the plastic-strain readout of CrashBoxNet-M, none of the evaluated models enforces temporal or contact
constraints.

\ifmeshdisc
\paragraph{Simulation model selection and validation.}
Validations of explicit crash simulations against experiments are often qualitative, based on pictures and photographs of deformed shapes, combined with quantitative QoI signals related to specific forces, displacements or accelerations.
Sometimes one single specific test case is of interest, which is implicitly used for calibration as well as validation. 
In contrast, the mesh study in this work compares the simulation with five tests at the corners and center of the tested thickness--velocity range, as well as test T4-2.5-7D (Appendix~\ref{app:meshconv}).
For meshes below 4\,mm the response of these six tests changes by only a few percent with further refinement. 
However, the remaining difference from the experiment depends on the design, ranging from a few percent to over 10\,\% for others. Using a single test for validation would therefore give an overly optimistic or pessimistic impression of the simulation error. 
Comparisons of simulations with several tests spanning the design space give a more realistic picture, and using held-out experimental results even more so. 
The agreement of the presented simulation models with the tests is similar to or slightly better than the 8--10\,\% reported for the non-public shell models of the same test series \cite{langseth1999}. 
The resulting error/difference estimates can also be used as a reference level at which a surrogate trained on the simulations reproduces the experiments (\S\ref{sec:threeway}). 
Benchmarks that score surrogates only against the
reference simulation still inherit the sim-to-real gap. 
\fi

\paragraph{Accessibility and usefulness.}
The study setup and results show that the presented simulation models, datasets, and baseline models can be used to address a small but nontrivial crash dynamics problem that can identify and highlight challenges and discrepancies along the workflow and discriminate models by several essential performance criteria introduced.  
The 4\,mm dataset is the less expensive starting point: a typical simulation runs in under 10 minutes on a laptop.
The two meshed simulation models differ in
detail, but they agree with the experiments about equally well. With the 4\,mm reduced data set, CrashBoxNet trains in about 1.4\,h on an RTX 3090 consumer graphics card, and other useful baseline results can be obtained using POD--GP within minutes. 
Although just a single basic example, the presented test case can be used together with the bumper example for educational purposes and to test new surrogate model approaches or modeling architectures for explicit crash dynamics.

\paragraph{One realization of a branching response.}
Like all the crash-surrogate datasets known to the author to date, the dataset provides one deterministic simulation per design. 
The full-field surrogate model and errors are measured against the single simulation result of the corresponding design.  
Where the response branches, as in the fold sequence of thin-walled tubes, this single simulation could, however, be considered as only one of several possible outcomes. 
The imperfection study illustrates this point: a perturbation far below the measured out-of-flatness already changes the fields of some designs, and at the measured out-of-flatness, nearly all designs are affected (\S\ref{sec:refsens}).
This implies that nearly identical tubes can fold differently. 
A similar effect occurs without any added perturbation: two of the test-B designs fold toward the opposite end from their nearest training designs on the 3\,mm mesh, but like them on the 4\,mm mesh (\S\ref{sec:threeway}).
These observations are in line with those of Sakaridis et al.~\cite{sakaridis2022} for the force history of circular tubes. They reported that a change of the imperfection magnitude by 1\,\% can, in some scenarios, alter the simulated force history by an amount comparable to the error of their neural network model, with the highest sensitivity where the deformation mode changes from axial crushing to global buckling, and they interpret such errors as a consequence of the intrinsic uncertainty of the crushing response. In the present study, the sensitivity appears in the full fields and already without a change of the folding mode: at the smallest perturbations the folded zone of some designs moves along the tube while all designs still fold symmetrically. At larger perturbations, some designs also change their folding mode (Appendix~\ref{app:refsens}). 
A surrogate that predicts one plausible fold pattern is assigned a large field error if the reference simulation happened to follow another pattern.
Errors in terms of integral QoIs seem to have this effect much more mildly, as, for example, the crush shortening changes by only a few percent.
The largest field errors, and part of the differences between the models, can therefore reflect which branch the reference took rather than how well a model represents the physics.
Therefore, also medians and per-design errors are reported alongside the means. 
Differences that are consistent over the designs (Table~\ref{tab:paired}) and on both meshes (Appendix~\ref{sec:mesh34}) are more informative than a single summary number.

This does not make the dataset unlearnable, since all models are trained and evaluated on the same deterministic reference. The results suggest that the response is rough in the design inputs where it branches or bifurcates. A deeper open question is whether the underlying physical task, which may be subject to chaotic responses, is actually learnable using a deterministic single-simulation-per-design approach. 
The results of this study are best read with this in mind. 
In principle, the same consideration applies to any surrogate benchmark built on single realizations of a problem where buckling and bifurcation can occur. 

\paragraph{Main reference results.}
For the evaluated configurations, the global kinematics are predicted well: on test A, all four models predict the crush shortening within 0.6--1.9\,\% on
average, the transformer models within 1\,\%. Such a scalar quantity is what metamodels have long predicted in crashworthiness
design optimization \cite{fang2005,fang2017}. 
The fields are harder (Table~\ref{tab:scorecard}), 
and endpoint accuracy does not imply a physically consistent trajectory
(\S\ref{sec:validity}). 
Overall, no model is ahead on every criterion, the classical POD--GP model included. 
The order depends on the performance criterion and on the statistic (Table~\ref{tab:scorecard}). Accuracy and performance also respond to the training budget, the mesh\ifbumper, and the example\fi{}, but only mildly to the frame window (\S\ref{sec:dsize}).

\section{Conclusion and outlook}\label{sec:conclusion}

This work presents CrashBoxSim, an open simulation model and full-field dataset of
dynamic progressive axial crushing with a lightweight neural surrogate baseline. 
The parameterized OpenRadioss simulation models are compared with experimental results in terms of permanent displacement for the 21 dynamic Langseth--Hopperstad tests, of which nine were held out. 
The simulation results are used to compose a full-field dataset with five through-thickness integration points and 80 stored output states per design, of which the benchmark task uses 40. 
An evaluation protocol is provided with independent test designs, experimental test cases, and an official evaluator.

CrashBoxNet, a compact transformer that predicts the full trajectory in a single forward pass, is shared as an open
baseline with its code and trained weights, and further methods can be added under the same protocol. Of its two variants, a monotone plastic-strain readout removes the decreases of the plastic strain without a measurable loss of accuracy. 
A space-time decoder variant brought no consistent improvement. 
\ifbumper On a second problem, the PhysicsNeMo bumper example, CrashBoxNet with its unchanged recipe reaches equal or lower mean errors than the shipped GeoTransolver recipe at a fraction of the training effort.\fi 

Reference results on the CrashBoxSim dataset for three neural surrogate pipelines
(PhysicsNeMo GeoTransolver, DeepONet and CrashBoxNet) and a classical POD--GP model show that, in the evaluated configurations, the transformer models predict the
final displacement of the tube on the independent test designs within about 1.1\,\% for typical designs and about 3.7--5.5\,\% on average. 
The corresponding errors of stress and plastic strain fields are larger. 
Furthermore, accurate endpoint fields do not guarantee a physically consistent trajectory. 
No model is ahead on every criterion; the order
depends on the criterion and on the statistic.
On the held-out experimental tests, the surrogates reproduce the simulated crush shortening within about 1--2\,\% on average, so that their error relative to the experiments is essentially that of the simulation model.
The study results showed that when geometric imperfections are added, the resulting simulation-based reference fields and corresponding field errors are very sensitive, whereas the crush shortening QoI is robust. The 4\,mm companion
dataset gives the same overall picture at less than half the simulation cost, and CrashBoxNet trains faster on it.
A small but non-trivial problem of explicit crash
dynamics can now be studied with limited time and hardware resources using the simulation models and dataset presented. 

\emph{Outlook.} The example was intentionally kept basic. Between the work presented here, the existing bumper example \cite{altairbumper}, and full-vehicle simulation models and data sets, there is still considerable opportunity space for medium-complexity simulation models and corresponding datasets.  

From a focused full-field surrogate modeling perspective, further model families such as graph-based and autoregressive simulators and constrained or QoI-aware surrogates are natural extensions. However, to represent the physical phenomena targeted by the surrogate models more truthfully, more fundamental underlying investigations on reproducibility and scatter of result fields from experiments and simulations that generate the data for validation and testing are necessary. 
The sensitivity of the reference simulation results to small imperfections motivates further work in several directions. 
On the evaluation side, simulating several realizations per design with realistic stochastic imperfections would turn the design reference results into a distribution or scatter band. This could serve as a noise floor per metric against which surrogate errors could be judged. On the modeling side, datasets that include such imperfections and the resulting response variability could enable the development of surrogates that accept the imperfections as an additional input or predict a distribution of fields rather than a single deterministic output.
These questions and challenges lie outside the present study and are the subject of follow-up work, along with further studies on imperfections, design robustness, and effects of the manufacturing processes on crash behavior.

\section*{Data, code, and reproducibility}

The simulation models and the dataset are archived at Zenodo in two records. The first \cite{crashboxsim}
(\url{https://doi.org/10.5281/zenodo.24429679}) contains the simulation models: the input decks of all designs on the 3 and 4\,mm
meshes, with the tools to regenerate and run them and the design of experiments. The second \cite{crashboxdata}
(\url{https://doi.org/10.5281/zenodo.24447942}) contains the full-field dataset on both meshes, the official evaluator, the code and
trained weights of CrashBoxNet and CrashBoxNet-M, and the per-design scores of the reference surrogates, so that new methods can be
compared with them design by design, and the simulated fields of the example in Figure~\ref{fig:refsens_folds}.\ifbumper{} The data of the bumper example are third-party data \cite{bumperdata}.\fi{} The input
decks, simulation data, and trained models are the author's own work and are released under CC BY 4.0, the code under Apache-2.0, so
that they can be reused, redistributed, and built upon.

\section*{Use of AI tools}
The author used generative AI tools (OpenAI GPT-5 and GPT-6; Anthropic Claude Opus and
Claude Fable) to draft and revise the manuscript and to generate and revise
the accompanying code. The research was conceived and directed by the author,
who reviewed and validated the outputs and takes full responsibility for the
final manuscript and code.

\section*{Acknowledgments}
This work was partially funded by the Deutsche Forschungsgemeinschaft (DFG, German Research Foundation) – Project number 465355776.

\appendix
\let\origsection\section
\renewcommand{\section}{\FloatBarrier\origsection}
\section{Solver settings and criteria}\label{app:solver}

All simulations were run with the explicit solver OpenRadioss in double precision, without mass scaling. The complete input decks, including all material and contact parameters, are available with the dataset \cite{crashboxsim}. The tube is meshed with QEPH shell elements. The experimental tests use the hardening law of their gauge; all other designs use the gauge laws
interpolated linearly in wall thickness.

The end time of each run was chosen so that the arrest of the tube is captured. A run is considered complete if peak crush occurs at least 3\,ms before the end time, the tube springs back, the impactor rebounds, and the impacted end has settled over the last millisecond. Of the 193 designs, 192 meet all criteria; the remaining one shows only a small elastic ringing of the end ring. The energy-balance error is at most 0.06\,\% of the impact energy, and the hourglass energy is at most 0.01\,\% of the internal energy. All designs fold in the symmetric mode. Eight thin, fast designs bottom out, with a late force above 1.5 times the mean; they are flagged but remain in the dataset.

\section{Mesh study and validation}\label{app:meshconv}

\begin{figure}[htbp]\centering
\figorplaceholder{\textwidth}{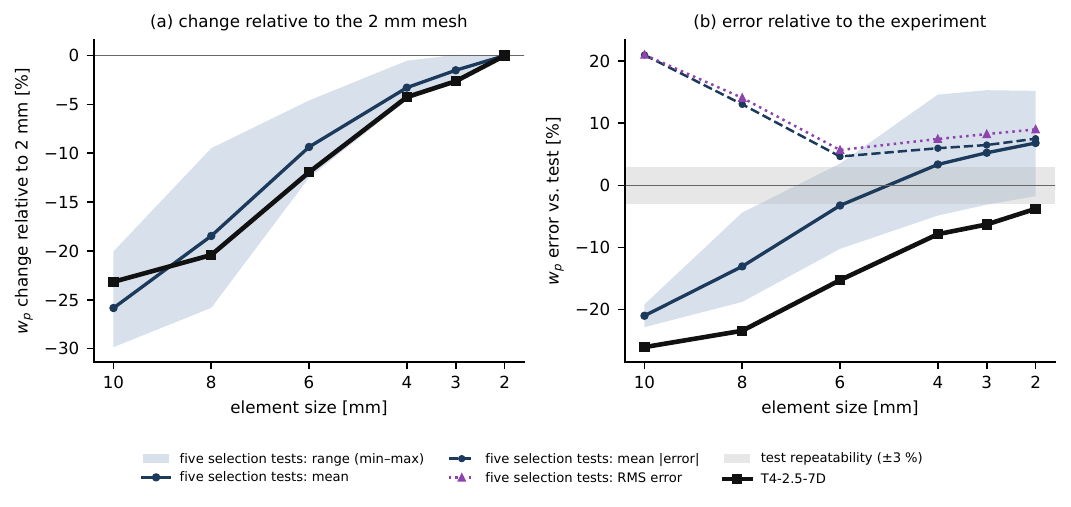}{Mesh study: T4-2.5-7D and the five selection tests vs element size (10--2\,mm).}
\caption{Mesh study: test T4-2.5-7D (bold) and the five selection tests (mean, mean absolute, and RMS error, and min--max range).
(a) Change of the permanent displacement relative to the 2\,mm mesh. (b) Error relative to the experiment; the gray band marks the test repeatability. 4\,mm: mean of three repeated runs (standard
deviation below 0.2\,\%).}
\label{fig:mesh}
\end{figure}

\paragraph{Mesh study.} The model was simulated on 10, 8, 6, 4, 3, and 2\,mm meshes for test T4-2.5-7D and the five selection
tests (Figure~\ref{fig:mesh}). Between 3 and 2\,mm the permanent displacement changes by at most 2.6\,\%, and the 3\,mm mesh is
selected as a compromise between this sensitivity and the simulation cost. The error relative to the experiments does not vanish
with refinement: for T4-2.5-7D it falls to 6.3\,\% at 3\,mm and 3.8\,\% at 2\,mm, but for the five selection tests the mean absolute
error stays at 6.0--7.5\,\% on the 4, 3, and 2\,mm meshes, with tests on both sides of the experiment. The remaining differences
therefore reflect the other modeling assumptions and the test scatter rather than the discretization. Coarse meshes respond too
stiffly (mean signed error $-21$\,\% at 10\,mm, $+6.8$\,\% at 2\,mm; Figure~\ref{fig:mesh}b). This is also why the 4\,mm mesh
agrees slightly better with all 21 tests than the 3\,mm mesh (6.8 against 7.6\,\%, Table~\ref{tab:valid21}) without being more
accurate: part of its agreement can be this stiffness compensating for other modeling errors. The mesh study concerns the permanent
displacement; it does not establish the convergence of the local fields.

\begin{table}[htbp]\centering\small
\caption{Simulation model vs the 21 dynamic T4 tests of \cite{langseth}: mean absolute error of the permanent displacement $w_p$
(simulation: shortening of the impacted end at the end time) and mean force ratio $F_{md,\mathrm{sim}}/F_{md,\mathrm{exp}}$ by gauge.
Development: the eleven tests of the five groups containing the selection tests; held-out: the nine tests of the four other groups;
all 21 also includes the test below the velocity range. The simulations of \cite{langseth1999} have an error of 9.1\,\% on their
nine tests.}
\label{tab:valid21}
\setlength{\tabcolsep}{4pt}
\begin{tabular}{lccccc}
\toprule
 & \multicolumn{4}{c}{mean $|w_p$ error$|$} & $F_{md}$ ratio by gauge \\
\cmidrule(lr){2-5}
mesh & all 21 & development (11) & held-out (9) & tests of \cite{langseth1999} (9) & 1.8 / 2.0 / 2.5\,mm \\
\midrule
4\,mm & 6.8\,\% & 6.4\,\% & 8.0\,\% & 5.0\,\% & 0.95 / 0.92 / 1.07 \\
\textbf{3\,mm (dataset)} & \textbf{7.6\,\%} & \textbf{6.9\,\%} & \textbf{9.1\,\%} & \textbf{5.7\,\%} & \textbf{0.94 / 0.91 / 1.05} \\
\bottomrule
\end{tabular}
\end{table}

\section{Configurations and hyperparameters}\label{app:hyper}

\subsection{CrashBoxNet: implementation details}\label{app:archdetail}

Table~\ref{tab:apptrain} lists the configuration and the training settings of CrashBoxNet and its variants.

\paragraph{Slice assignment.}
The slice assignment of Eq.~\eqref{eq:pa} differs from the original implementation in one
detail. The per-head slice logits are computed from the full-width
node feature by a single linear map
($d \to \mathrm{heads}\times\mathrm{slices}$), rather than from the
per-head projected feature ($d/\mathrm{heads} \to \mathrm{slices}$)
\cite{transolver}, so that each head's assignment can use the full
node feature. The slice-token
attention otherwise follows the Transolver.

\paragraph{Space-time decoder (CrashBoxNet-ST).}
CrashBoxNet-ST adds a gated space-time decoder to the frame-independent readout. The per-node latents are softly assigned to 64
learned decoder slice tokens and pooled, as in the physics attention of the backbone. Each slice token is expanded into twelve
temporal mode tokens by adding learned mode embeddings, and two transformer blocks apply self-attention among the mode tokens of
each slice. The mode latents are scattered back to the nodes through the same soft assignment and added to a per-node projection of
the backbone latent; per-field linear heads turn them into twelve coefficients per output channel, which a fixed discrete cosine
transform (DCT) basis expands to the 40 frames. The correction of every frame is thus a combination of twelve smooth temporal
modes shared along the trajectory. It is added to the frame-independent readout through one scalar gate per field, initialized
at zero, $\hat u_f=\hat u_f^{\mathrm{fi}}+g_f\,\hat u_f^{\mathrm{st}}$, in the spirit of ReZero \cite{rezero}, so that the variant
initially reproduces its frame-independent pathway. The temporal attention operates on the slice tokens rather than on all
11\,232 nodes.

\begin{table}[htbp]\centering\small
\caption{Configuration and training settings of CrashBoxNet and its variants (training: reference settings retained by the screen,
Appendix~\ref{app:tune}; shared across seeds).}
\label{tab:apptrain}
\begin{tabular}{@{}lp{0.68\textwidth}@{}}
\toprule
\multicolumn{2}{@{}l}{\emph{architecture}} \\
blocks / width / heads & 6 / 160 / 8 (CrashBoxNet-ST: width 128) \\
slices / MLP ratio & 256 / 4 \\
design conditioning & FiLM after the encoder and in every block (Eq.~\eqref{eq:film}) \\
outputs & $T=40$ frames: displacement, and stress and plastic strain at $G=5$ points \\
readout & per-field linear heads (CrashBoxNet-M: monotone plastic strain, Eq.~\eqref{eq:mono}; CrashBoxNet-ST: plus the gated
space-time decoder with 64 decoder slice tokens, temporal width 256, two temporal blocks, four heads, and a 12-term DCT basis) \\
parameters & 3.86\,M (CrashBoxNet, CrashBoxNet-M), 3.94\,M (CrashBoxNet-ST) \\
\midrule
\multicolumn{2}{@{}l}{\emph{training}} \\
optimizer & AdamW \cite{adamw}, lr $10^{-3}$, weight decay $10^{-4}$ \\
schedule & cosine decay, 5-epoch linear warmup \\
epochs / batch & 2000 / 2 \\
EMA decay & 0.999 (EMA weights used for evaluation \cite{polyak}) \\
precision / compile & bf16 autocast; \texttt{torch.compile} \\
gradient clip & 1.0 (global norm) \\
loss & Eqs.~\eqref{eq:loss} and~\eqref{eq:grad}; $w_{\max}{=}1$, $\beta{=}10$, $w_{\mathrm{grad}}{=}100$ \\
normalization & per-field unit-variance (train-split statistics, stored with checkpoints) \\
augmentation & none \\
peak GPU memory (batch 2) & 6.7 / 7.0\,GB (CrashBoxNet / -ST; RTX 3090, App.~\ref{sec:cost}) \\
\bottomrule
\end{tabular}
\end{table}

\subsection{Reference models}

\paragraph{DeepONet.} The DeepONet of \S\ref{sec:headtohead} is a standard branch--trunk DeepONet \cite{deeponet} implemented for
this study in plain PyTorch, sharing the data pipeline, normalization, residual-motion target, and evaluation code of CrashBoxNet
(Table~\ref{tab:appdon}). Because the topology is fixed and the coordinates differ only slightly, the trunk is evaluated on one shared
grid (the first training design's coordinates); the checkpoint is chosen every 1{,}000 steps by the displacement error on the
validation designs, with the trunk on each design's own coordinates, and the reported scores use the shared grid.

\begin{table}[htbp]\centering\small
\caption{DeepONet baseline configuration. GELU: Gaussian error linear unit.}
\label{tab:appdon}
\begin{tabular}{lp{0.66\textwidth}}
\toprule
basis dimension $p$ & 352 \\
trunk & 4-layer MLP, width 832, GELU; input $(x,y,z,t)$ + sin/cos of $t$ (10 freq.) \\
branch & 3-layer MLP, width 448, GELU; input: the two design scalars \\
output & $y_c(q)=\sum_k \beta_c^k(g)\,\phi_k(q) + b_c$, $C{=}3{+}2G$ channels ($G{=}5$) \\
parameters & 3.96\,M \\
optimizer / schedule & AdamW, lr $10^{-3}$, weight decay $10^{-4}$, 500-step warmup \\
regularization & dropout 0.1 \\
budget / selection & 400{,}000 steps (screen choice; initial recipe: 25{,}000); query batch 16{,}384; best on the validation designs \\
precision / compile & bf16 autocast; \texttt{torch.compile} \\
\bottomrule
\end{tabular}
\end{table}

\section{Evaluation protocol}\label{app:protocol}

\begin{figure}[htbp]\centering
\figorplaceholder{0.8\textwidth}{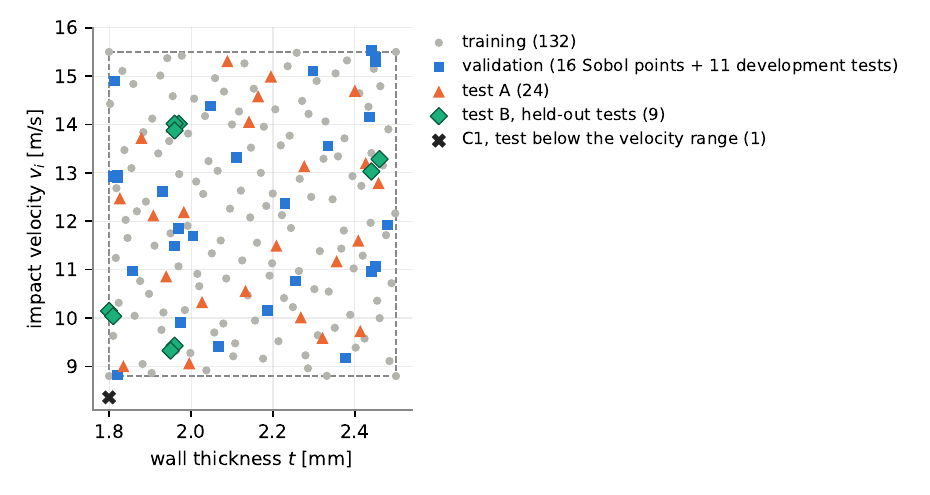}{Designs in the $(t,v_i)$ plane: training, validation, test A, test B, C1.}
\caption{Design of experiments in the thickness--velocity plane: training, validation (including the eleven development tests),
test A, test B (held-out tests), and C1 (the test below the velocity range, not evaluated). Dashed: the design box.}
\label{fig:doe}
\end{figure}

Table~\ref{tab:protocol} summarizes the protocol for every model, and Table~\ref{tab:spec} specifies the task and the metrics.
Figure~\ref{fig:doe} shows the designs of the four sets in the thickness--velocity plane.

\begin{table}[htbp]\centering\small
\caption{Evaluation protocol. Selection lists every use of data for a choice (configuration, budget, or checkpoint).}
\label{tab:protocol}
\footnotesize
\begin{tabular}{@{}lllll@{}}
\toprule
model & selection data & budget & checkpoint & seeds \\
\midrule
\multicolumn{5}{@{}l}{training: 132 designs; validation: 27; test A: 24; test B: 9} \\
CrashBoxNet & 27 val.\ (screens, App.~\ref{app:tune}) & 2000 ep. & final (EMA) & 3 \\
CrashBoxNet-ST, CrashBoxNet-M & recipe of CrashBoxNet & 2000 ep. & final (EMA) & 3 \\
GeoTransolver & 27 val.\ (screen, App.~\ref{app:tune}) & 2000 ep. & final & 3 \\
DeepONet & 27 val.\ (screen, checkpoint) & 400k steps & best on the 27 val. & 3 \\
POD--GP & 27 val.\ (number of modes) & --- & --- & --- \\
\bottomrule
\end{tabular}
\end{table}

\begin{table}[htbp]\centering\small
\caption{Task and metric specification (complements \S\ref{sec:metrics}); the exact definitions of the metrics are those of the official evaluator released with the dataset \cite{crashboxdata}.}
\label{tab:spec}
\footnotesize
\begin{tabular}{@{}p{0.2\textwidth}p{0.76\textwidth}@{}}
\toprule
hardening law & not a model input: the gauge law for the tests, the thickness-interpolated law for all other
designs (given per design in the decks); at the thicknesses of the tests the two differ by 0.9\,\% on average in
flow stress (plastic strain up to 0.5) \\
crush QoI & $\delta=-\min_i\Delta z_i$ over all nodes at the final frame \\
kinematic energy & $v$ from central differences of the mean axial displacement of the impacted end ring over the 40 frames, $v(0)=v_i$, for prediction and simulation alike; arrest = minimum of $\tfrac12Mv^2$ within the first 35 frames, for prediction and simulation separately; shortening made monotone by its running maximum; both curves interpolated to 60 equidistant shortening values up to the simulated shortening at arrest (a prediction that arrests earlier keeps its energy at arrest); root-mean-square difference in \% of $E_0$ \\
max node error & largest nodal position error at the final frame, averaged over the designs of a split \\
designs above 10\,\% & number of designs per split, averaged over the seeds (hence fractional values) \\
consistency & per seed: strain decrements averaged over the designs, penetration as the maximum and fold distance as the minimum over the designs; the nodal fold distance is a proximity measure, not a shell-surface contact test \\
\bottomrule
\end{tabular}
\end{table}

\section{Hyperparameter screens}\label{app:tune}

All screens compare runs on the 27 validation designs, the transformer models at 500 epochs.

\paragraph{Gradient-term weight.} The weight $w_{\mathrm{grad}}$ of the gradient term (Eq.~\eqref{eq:grad}) was screened first
(Table~\ref{tab:wgrad}). The value $w_{\mathrm{grad}}=100$ was chosen: it has the lowest displacement and plastic-strain errors, a stress error within the seed spread of the lowest, and a roughness error about a quarter of that without the term. Larger weights lower the roughness error further but raise all three field errors again.

\begin{table}[htbp]\centering\small
\caption{Screen of the weight of the gradient term of CrashBoxNet on the 27 validation designs (500 epochs, final-frame \relL{} in \%,
mean $\pm$ sd over three seeds; roughness error at $\tau=0.1$). $^{*}$One seed.}
\label{tab:wgrad}
\setlength{\tabcolsep}{5pt}\footnotesize
\begin{tabular}{lcccc}
\toprule
$w_{\mathrm{grad}}$ & displacement & stress & strain & roughness error \\
\midrule
0 & 3.23 $\pm$ 0.57 & 8.54 $\pm$ 0.50 & 5.99 $\pm$ 0.57 & 2.04 \\
10 & 3.07 $\pm$ 0.65 & 8.68 $\pm$ 0.62 & 6.35 $\pm$ 0.83 & 0.98 \\
30 & 2.50 $\pm$ 0.69 & 8.30 $\pm$ 0.21 & 5.62 $\pm$ 0.52 & 0.69 \\
100 (selected) & 2.25 $\pm$ 0.55 & 8.35 $\pm$ 0.21 & 5.30 $\pm$ 0.66 & 0.47 \\
300$^{*}$ & 2.68 & 8.76 & 6.00 & 0.35 \\
1000$^{*}$ & 2.74 & 9.51 & 6.65 & 0.27 \\
\bottomrule
\end{tabular}
\end{table}

\paragraph{Optimizer settings.} CrashBoxNet (with $w_{\mathrm{grad}}=100$) and GeoTransolver were then screened with the same
number of runs: three reference seeds and five variants of learning rate and batch size; DeepONet with seven variants of its own
settings (Table~\ref{tab:screen}). A variant replaces the reference if it improves one of the three field errors by more than twice
the standard deviation of the reference seeds without worsening another by that margin. If several variants qualify, the one with the clearest improvement is adopted; settings are varied one at a time. The
screens keep the reference for CrashBoxNet and select a four-fold learning rate for GeoTransolver and 400\,000 training steps for
DeepONet.

\begin{table}[htbp]\centering\small
\caption{Optimizer screens on the 27 validation designs (final-frame \relL{} in \%; stress and plastic strain as layer means;
transformer models at 500 epochs): reference setting (mean $\pm$ sd over three seeds) and every variant tried (one seed); learning
rate (lr) and query batch as multiples of the reference. $^{\dagger}$Selected setting. The CrashBoxNet reference is the
$w_{\mathrm{grad}}=100$ row of Table~\ref{tab:wgrad}.}
\label{tab:screen}
\setlength{\tabcolsep}{4pt}\footnotesize
\begin{tabular}{llccc}
\toprule
model & setting & displacement & stress & strain \\
\midrule
CrashBoxNet & reference: lr $10^{-3}$, batch 2 (retained) & 2.25 $\pm$ 0.55 & 8.35 $\pm$ 0.21 & 5.30 $\pm$ 0.66 \\
 & lr $\times$0.25 & 3.22 & 9.83 & 7.03 \\
 & lr $\times$0.5 & 3.14 & 8.89 & 6.31 \\
 & lr $\times$2 & 2.45 & 8.82 & 5.80 \\
 & batch 1 & 2.97 & 8.35 & 5.98 \\
 & batch 4 & 1.54 & 8.32 & 5.18 \\
\midrule
GeoTransolver & reference: lr $10^{-4}$, batch 2 & 3.59 $\pm$ 0.77 & 17.97 $\pm$ 0.38 & 11.96 $\pm$ 1.16 \\
 & lr $\times$2 & 3.12 & 16.45 & 9.69 \\
 & lr $\times$4$^{\dagger}$ & 2.79 & 14.93 & 8.17 \\
 & lr $\times$8 & 3.48 & 16.71 & 9.83 \\
 & batch 1 & 3.78 & 17.38 & 11.07 \\
 & batch 4 & 4.17 & 18.57 & 13.68 \\
\midrule
DeepONet & reference: 25\,000 steps & 4.52 $\pm$ 0.05 & 11.23 $\pm$ 0.04 & 9.35 $\pm$ 0.06 \\
 & lr $\times$0.5 & 4.50 & 12.07 & 10.37 \\
 & lr $\times$2 & 4.16 & 10.66 & 8.49 \\
 & lr $\times$4 & 4.60 & 10.81 & 8.45 \\
 & query batch $\times$0.5 & 4.42 & 11.28 & 9.29 \\
 & query batch $\times$2 & 4.31 & 11.07 & 9.00 \\
 & 100\,000 steps & 4.04 & 9.62 & 7.56 \\
 & 400\,000 steps$^{\dagger}$ & 3.72 & 9.22 & 7.20 \\
\bottomrule
\end{tabular}
\end{table}

\paragraph{Components of CrashBoxNet.} With the same protocol (500 epochs, three seeds, validation designs), components of CrashBoxNet were removed or replaced, one at a time (Table~\ref{tab:ablation}; discussed in \S\ref{sec:components}).

\begin{table}[htbp]\centering\small
\caption{Component screen of CrashBoxNet on the 27 validation designs (500 epochs, final-frame \relL{} in \%, mean $\pm$ sd over three
seeds; stress and plastic strain as layer means). One change per row against the final recipe; the first two rows are the
$w_{\mathrm{grad}}=100$ and $w_{\mathrm{grad}}=0$ runs of Table~\ref{tab:wgrad}.}
\label{tab:ablation}
\setlength{\tabcolsep}{4pt}\footnotesize
\resizebox{\textwidth}{!}{%
\begin{tabular}{lcccc}
\toprule
setting & displacement & median displacement & stress & strain \\
\midrule
CrashBoxNet (final recipe) & 2.25 $\pm$ 0.55 & 0.82 $\pm$ 0.04 & 8.35 $\pm$ 0.21 & 5.30 $\pm$ 0.66 \\
without the gradient term & 3.23 $\pm$ 0.57 & 1.36 $\pm$ 0.10 & 8.54 $\pm$ 0.50 & 5.99 $\pm$ 0.57 \\
no node-error penalty ($w_{\max}=0$) & 2.82 $\pm$ 0.08 & 0.99 $\pm$ 0.04 & 8.45 $\pm$ 0.26 & 5.80 $\pm$ 0.29 \\
absolute-position instead of residual-motion target & 2.47 $\pm$ 0.70 & 0.96 $\pm$ 0.07 & 8.20 $\pm$ 0.34 & 5.52 $\pm$ 0.51 \\
displacement normalized per coordinate instead of per field & 3.18 $\pm$ 0.19 & 0.97 $\pm$ 0.09 & 10.13 $\pm$ 0.25 & 7.22 $\pm$ 0.39 \\
FiLM after the input embedding only & 2.93 $\pm$ 0.10 & 0.76 $\pm$ 0.01 & 8.72 $\pm$ 0.08 & 6.23 $\pm$ 0.22 \\
\bottomrule
\end{tabular}}
\end{table}

\section{Training-set size and training length}\label{app:dsize}

The training set is nested (\S\ref{sec:splits}): its first 32 and 64 Sobol points with the four corners give subsets of 36 and 68
designs. CrashBoxNet and GeoTransolver were trained on them with their final recipes and the number of optimizer updates of the final
models, and POD--GP was refitted, with the number of modes chosen on the validation designs and limited by the number of training designs (Table~\ref{tab:datascaling}). The training length was checked with seed 0 of CrashBoxNet and
GeoTransolver at 500 to 4000 epochs (Table~\ref{tab:epochs}).

\begin{table}[htbp]\centering\small
\caption{Training-set size: nested subsets of 36 and 68 training designs (one seed, the same number of optimizer updates as the final
models) and the full training set of 132 designs (final models, mean $\pm$ sd over three seeds; POD--GP deterministic); final-frame
\relL{} in \%, displacement mean and median, stress and plastic strain as layer means.}
\label{tab:datascaling}
\setlength{\tabcolsep}{3.5pt}\footnotesize
\begin{tabular}{lcccccc}
\toprule
model & designs & val displacement & test-A displacement & test-A median & test-A stress & test-A strain \\
\midrule
CrashBoxNet & 36 & 4.36 & 6.40 & 2.31 & 14.60 & 11.48 \\
 & 68 & 3.67 & 5.78 & 1.37 & 12.61 & 10.55 \\
 & 132 & 2.08 $\pm$ 0.41 & 3.70 $\pm$ 0.14 & 1.10 & 9.64 $\pm$ 0.29 & 7.07 $\pm$ 0.31 \\
\midrule
GeoTransolver & 36 & 5.92 & 6.21 & 2.41 & 14.97 & 10.56 \\
 & 68 & 3.45 & 7.41 & 1.68 & 13.85 & 11.98 \\
 & 132 & 2.58 $\pm$ 0.19 & 5.45 $\pm$ 0.71 & 1.12 & 12.52 $\pm$ 0.51 & 9.34 $\pm$ 0.98 \\
\midrule
POD--GP & 36 & 9.69 & 11.05 & 6.81 & 15.44 & 14.18 \\
 & 68 & 4.51 & 7.37 & 2.54 & 14.42 & 12.85 \\
 & 132 & 3.72 & 6.14 & 1.99 & 10.73 & 9.31 \\
\bottomrule
\end{tabular}
\end{table}

\begin{table}[htbp]\centering\small
\caption{Training length (seed 0; final-frame \relL{} in \%; 500 epochs = screen run, 2000 epochs = final model). The 500-epoch run of CrashBoxNet was scored on the validation designs only.}
\label{tab:epochs}
\setlength{\tabcolsep}{5pt}
\begin{tabular}{llcccc}
\toprule
model & error & 500 & 1000 & 2000 & 4000 \\
\midrule
CrashBoxNet & val displacement & 2.47 & 1.84 & 2.54 & 2.39 \\
 & test-A displacement & -- & 3.50 & 3.62 & 3.91 \\
 & test-A stress & -- & 9.70 & 9.65 & 9.70 \\
GeoTransolver & val displacement & 2.79 & 3.22 & 2.36 & 2.55 \\
 & val stress & 14.93 & 13.48 & 9.75 & 8.65 \\
 & test-A displacement & 4.57 & 4.37 & 6.26 & 6.79 \\
 & test-A stress & 15.90 & 13.93 & 12.86 & 12.26 \\
\bottomrule
\end{tabular}
\end{table}

\section{Frame-window study}\label{app:framewindow}

CrashBoxNet, GeoTransolver, and DeepONet (final recipes, three seeds each) and POD--GP were retrained on four frame windows of the
same 3\,mm simulations: T32 and T64 (the first 80\,\% of the 40- and 80-frame data, ending at $\tau=0.8$), T40 (the
benchmark task), and T80 (all stored states). All models are scored with the official evaluator at the same 32 instants, up to
$\tau=0.8$ (Table~\ref{tab:framewindow}). The displacement errors differ from those of the benchmark window by about 0.7 points at most.
The stress and plastic-strain errors differ by less than one point; the stress errors of the networks are somewhat higher for the two windows that end at $\tau=0.8$
than for the benchmark window. POD--GP is practically independent of the window. Table~\ref{tab:framewindow} shows test A; the
validation designs give the same picture. The choice of the frame window therefore hardly changes the comparison.

\begin{table}[htbp]\centering\small
\caption{Frame-window study on test A (3\,mm, 24 designs): \relL{} in \% of the models trained on 32, 40 (the benchmark task),
64, or 80 output frames, all scored at the same 32 instants up to $\tau=0.8$ (the T40 values therefore differ slightly from those
of the final frame in the other tables). Displacement at the last of these instants; stress and plastic strain as layer means.
Networks: mean over three seeds; POD--GP: deterministic. DeepONet: evaluated on each design's own coordinates in this study (on the shared grid elsewhere, Appendix~\ref{app:hyper}).}
\label{tab:framewindow}
\setlength{\tabcolsep}{3pt}\footnotesize
\begin{tabular}{lcccc@{\hspace{16pt}}cccc@{\hspace{16pt}}cccc}
\toprule
 & \multicolumn{4}{c}{displacement} & \multicolumn{4}{c}{von Mises stress} & \multicolumn{4}{c}{plastic strain} \\
\cmidrule(lr){2-5}\cmidrule(lr){6-9}\cmidrule(lr){10-13}
model & T32 & T40 & T64 & T80 & T32 & T40 & T64 & T80 & T32 & T40 & T64 & T80 \\
\midrule
CrashBoxNet & 3.64 & 3.68 & 4.03 & 3.68 & 10.32 & 9.69 & 10.53 & 9.94 & 6.98 & 7.07 & 7.28 & 7.01 \\
GeoTransolver & 4.87 & 5.43 & 5.66 & 4.71 & 12.83 & 12.53 & 13.32 & 12.35 & 8.52 & 9.34 & 9.52 & 8.38 \\
DeepONet & 6.13 & 5.94 & 6.06 & 6.08 & 11.34 & 10.74 & 11.22 & 10.73 & 9.99 & 9.90 & 9.79 & 10.03 \\
POD--GP & 6.16 & 6.14 & 6.16 & 6.14 & 10.82 & 10.80 & 10.82 & 10.72 & 9.31 & 9.31 & 9.31 & 9.31 \\
\bottomrule
\end{tabular}
\end{table}

\section{Additional results}\label{app:addres}

Table~\ref{tab:freshtest} gives the final-frame errors of all models, including the two variants of CrashBoxNet, on the
validation designs, test A, and test B, with their seed spreads. On test B the mean displacement errors of all models are dominated
by two of the nine designs (T4-1.8-1D and T4-1.8-5D), whose errors exceed 10\,\% for every model; the medians are 2.4--4.8\,\%. Both lie at the thin end of the thickness range: on the 3\,mm mesh their folds develop toward the impacted end, whereas those of their nearest training designs develop toward the clamp; on the 4\,mm mesh they fold like their neighbors and are predicted well.
Table~\ref{tab:paired} lists the paired comparisons of CrashBoxNet with the other models on test A.

The comparison with the experiments (\S\ref{sec:threeway}) gives the same picture on the eleven development tests in the validation set: the shortening of the impacted end predicted by the
surrogates differs from the measured permanent displacement by 6.3--6.9\,\% (simulation: 6.9\,\%) and from the simulated shortening by 0.3--0.7\,\%.

\begin{figure}[htbp]\centering
\figorplaceholder{\textwidth}{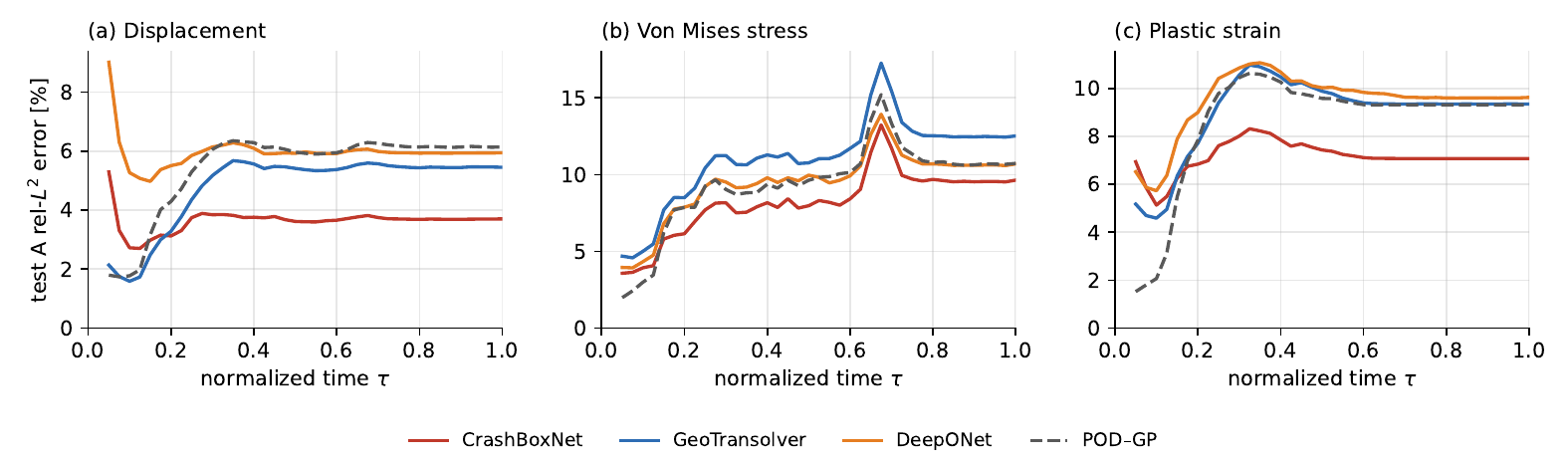}{Per-frame displacement, stress and plastic-strain rel-L2 over normalized time on test A, mean over the designs, four models.}
\caption{Errors over normalized time $\tau$ on the 24 test-A designs: per-frame \relL{} in \% of (a) the displacement, (b) the von
Mises stress, and (c) the equivalent plastic strain (layer means), mean over the designs of the error averaged over the seeds
(networks: three seeds; POD--GP: deterministic). The first output frame ($\tau=0.025$), where the displacement is still close to
zero, is omitted. The stress errors peak during the elastic springback after the peak crush ($\tau\approx0.68$), when the
stresses unload; after the arrest all errors stay nearly constant.}
\label{fig:errtime}
\end{figure}

Over normalized time, the errors of all models on test A settle as the
tube arrests, except for a stress peak during the elastic springback after the peak crush; early in the crush POD--GP has the lowest
stress and strain errors, and from about $\tau=0.2$ CrashBoxNet has the lowest errors in all three fields (Figure~\ref{fig:errtime}).

\begin{table}[htbp]\centering\small
\caption{Final-frame errors of all models on the validation designs, test A, and test B: \relL{} in \% of the displacement,
the von Mises stress, and the equivalent plastic strain (layer means), mean $\pm$ sd over three seeds (POD--GP: deterministic).}
\label{tab:freshtest}
\setlength{\tabcolsep}{3pt}\footnotesize
\resizebox{\textwidth}{!}{%
\begin{tabular}{lccccccccc}
\toprule
 & \multicolumn{3}{c}{displacement [\%]} & \multicolumn{3}{c}{von Mises stress [\%]} & \multicolumn{3}{c}{plastic strain [\%]} \\
\cmidrule(lr){2-4}\cmidrule(lr){5-7}\cmidrule(lr){8-10}
method & val (27) & test A (24) & test B (9) & val (27) & test A (24) & test B (9) & val (27) & test A (24) & test B (9) \\
\midrule
CrashBoxNet & 2.08 $\pm$ 0.41 & 3.70 $\pm$ 0.14 & 13.71 $\pm$ 0.04 & 8.16 $\pm$ 0.57 & 9.64 $\pm$ 0.29 & 13.79 $\pm$ 0.16 & 4.96 $\pm$ 0.57 & 7.07 $\pm$ 0.31 & 18.20 $\pm$ 0.17 \\
CrashBoxNet-M & 2.43 $\pm$ 0.28 & 3.43 $\pm$ 0.30 & 13.68 $\pm$ 0.27 & 7.92 $\pm$ 0.28 & 9.50 $\pm$ 0.37 & 13.91 $\pm$ 0.11 & 5.42 $\pm$ 0.46 & 7.05 $\pm$ 0.49 & 18.23 $\pm$ 0.17 \\
CrashBoxNet-ST & 2.45 $\pm$ 0.52 & 4.06 $\pm$ 0.27 & 13.68 $\pm$ 0.07 & 8.09 $\pm$ 0.25 & 10.10 $\pm$ 0.21 & 13.80 $\pm$ 0.16 & 5.31 $\pm$ 0.61 & 7.65 $\pm$ 0.45 & 18.26 $\pm$ 0.09 \\
GeoTransolver & 2.58 $\pm$ 0.19 & 5.45 $\pm$ 0.71 & 13.80 $\pm$ 0.16 & 10.04 $\pm$ 0.28 & 12.52 $\pm$ 0.51 & 15.85 $\pm$ 0.25 & 5.50 $\pm$ 0.18 & 9.34 $\pm$ 0.98 & 18.64 $\pm$ 0.34 \\
DeepONet & 3.70 $\pm$ 0.01 & 5.94 $\pm$ 0.18 & 14.22 $\pm$ 0.72 & 9.18 $\pm$ 0.03 & 10.70 $\pm$ 0.14 & 15.34 $\pm$ 0.20 & 7.06 $\pm$ 0.13 & 9.62 $\pm$ 0.23 & 19.35 $\pm$ 0.62 \\
POD--GP & 3.72 & 6.14 & 13.81 & 9.89 & 10.73 & 15.85 & 7.34 & 9.31 & 19.44 \\
\bottomrule
\end{tabular}}
\end{table}

\begin{table}[htbp]\centering\small
\caption{Paired comparison of CrashBoxNet with the other models on test A (24 designs; per design the error averaged over the
seeds): number of designs on which CrashBoxNet has the lower error, and in parentheses the mean error of the other model in \%
(CrashBoxNet: 3.70, 9.64, and 7.07\,\%).}
\label{tab:paired}
\setlength{\tabcolsep}{4pt}\footnotesize
\begin{tabular}{lccc}
\toprule
other model & displacement & stress & plastic strain \\
\midrule
without the gradient term & 21/24 (3.90) & 11/24 (9.54) & 13/24 (7.04) \\
CrashBoxNet-M & 13/24 (3.43) & 10/24 (9.50) & 17/24 (7.05) \\
CrashBoxNet-ST & 12/24 (4.06) & 16/24 (10.10) & 20/24 (7.65) \\
GeoTransolver & 16/24 (5.45) & 22/24 (12.52) & 18/24 (9.34) \\
DeepONet & 23/24 (5.94) & 19/24 (10.70) & 22/24 (9.62) \\
POD--GP & 20/24 (6.14) & 21/24 (10.73) & 18/24 (9.31) \\
\bottomrule
\end{tabular}
\end{table}

\paragraph{Trajectory-consistency diagnostics.}
Three diagnostics are applied to the predicted trajectories (test A: Tables~\ref{tab:scorecard} and~\ref{tab:components}). (a) Plastic-strain monotonicity: a decrease counts when the predicted through-thickness-mean strain of a node drops by more than $10^{-4}$ between consecutive
frames; reported are the sum of these decreases relative to the summed final strain, and the share of (frame, node) steps with a decrease. (b) Ground-plane penetration: the deepest predicted position below
the rigid base plane over all frames. (c) Fold proximity: the smallest final-frame distance between nodes that are initially more
than 12\,mm apart, which is about 1.8\,mm (one shell thickness) in the simulation. On the validation designs and on test B the
networks show the same pattern; POD--GP, which does not penetrate the base plane on test A and test B, penetrates it by 2.8\,mm on
the validation designs.

\section{Roughness and the gradient term}\label{app:roughness}

\begin{figure}[htbp]\centering
\figorplaceholder{0.508\textwidth}{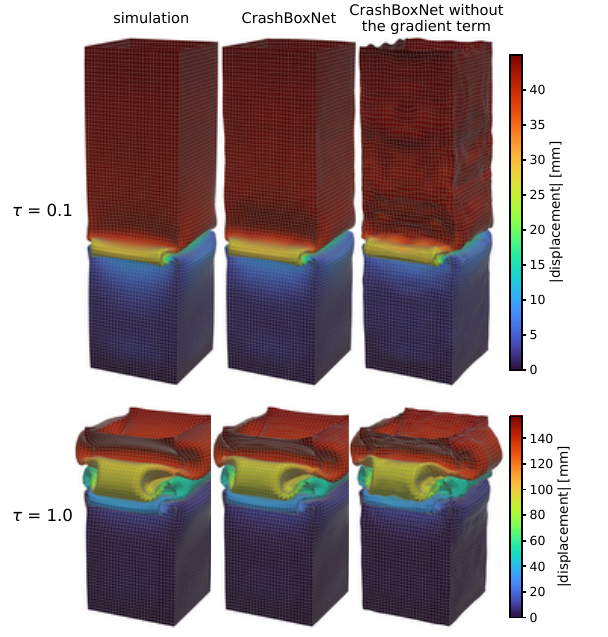}{Test-A design ta014 at $\tau=0.1$ and at the final frame: simulation, CrashBoxNet, CrashBoxNet without the gradient term.}
\caption{Displacement of test-A design ta014 ($t=1.98$\,mm, $v_i=12.2$\,m/s) early in the crush ($\tau=0.1$, top) and at the final
frame ($\tau=1$, bottom): simulation, CrashBoxNet, and CrashBoxNet trained without the gradient term (seed 0), colored by
$|$displacement$|$ (one scale per row). At the final frame both predictions look alike, and their displacement errors are close
(1.1 and 1.3\,\%). Early in the crush, the prediction without the gradient term ripples from node to node on the still straight
walls, although its displacement error is only moderately larger (3.9 against 2.6\,\%); its roughness error, relative to the
roughness of the simulation, is 1.4 against 0.4.}
\label{fig:roughness}
\end{figure}

Figure~\ref{fig:roughness} shows the effect of the gradient term on one test-A design early in the crush and at the final frame.
Table~\ref{tab:gradsettings} lists the displacement and roughness errors with and without the term in four settings (3 and 4\,mm
meshes, CrashBoxNet and CrashBoxNet-ST).

\begin{table}[htbp]\centering\small
\caption{The gradient term in four settings: test-A displacement error (\relL{} in \%, final frame) and roughness error at
$\tau=0.1$ without and with the term, same recipe otherwise (2000 epochs, mean $\pm$ sd over three seeds).}
\label{tab:gradsettings}
\setlength{\tabcolsep}{4pt}\footnotesize
\begin{tabular}{lcccc}
\toprule
 & \multicolumn{2}{c}{displacement} & \multicolumn{2}{c}{roughness error} \\
\cmidrule(lr){2-3}\cmidrule(lr){4-5}
setting & without & with & without & with \\
\midrule
CrashBoxNet, 3\,mm & 3.90 $\pm$ 0.48 & 3.70 $\pm$ 0.14 & 1.56 $\pm$ 0.17 & 0.38 $\pm$ 0.01 \\
CrashBoxNet, 4\,mm & 3.08 $\pm$ 0.57 & 2.94 $\pm$ 0.40 & 1.27 $\pm$ 0.15 & 0.26 $\pm$ 0.01 \\
CrashBoxNet-ST, 3\,mm & 4.44 $\pm$ 0.41 & 4.06 $\pm$ 0.27 & 1.59 $\pm$ 0.03 & 0.39 $\pm$ 0.01 \\
CrashBoxNet-ST, 4\,mm & 3.11 $\pm$ 0.53 & 2.56 $\pm$ 0.33 & 1.18 $\pm$ 0.01 & 0.27 $\pm$ 0.00 \\
\bottomrule
\end{tabular}
\end{table}

\ifmeshfourmain\else
\section{The 4\,mm companion dataset}\label{sec:mesh34}

\meshfourbody
\fi

\section{Sensitivity of the reference to small imperfections}\label{app:refsens}

The 24 test-A designs were simulated again with the unchanged dataset model (same design parameters, trigger, end time, solver build,
and thread count) plus a random out-of-flatness: a Gaussian random field of wall-normal node offsets with correlation lengths of
20\,mm around the tube and 40\,mm along it, scaled to a given peak amplitude and added to the deterministic trigger. The measured
out-of-flatness of the extrusions is below $\pm$0.04\,mm \cite{langseth} (about 0.07\,mm on one specimen \cite{langseth1999}); its
shape and correlation were not measured, so the correlation lengths are assumptions. At each peak of 0.001, 0.002, 0.004, 0.01,
0.02, and 0.04\,mm, three independent fields per design (different random seeds) were used, on the 3 and on the 4\,mm mesh. A control
run of each design without the field measures the solver repeatability. The trained models were not changed: their existing test-A
predictions are scored against each perturbed reference.

\begin{figure}[htbp]\centering
\figorplaceholder{0.9\textwidth}{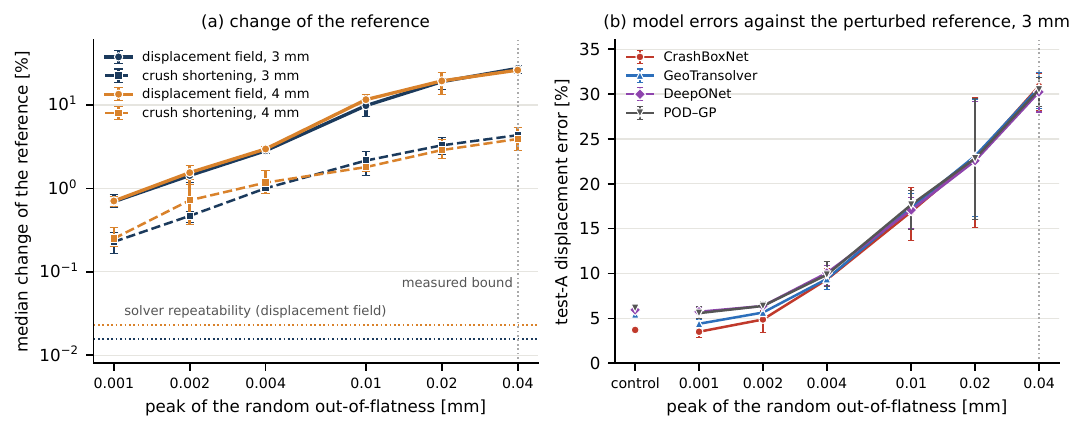}{Reference sensitivity vs the peak of the random out-of-flatness: (a) median change of the reference (displacement field, crush shortening; 3 and 4 mm), (b) model errors against the perturbed references (3 mm).}
\caption{Change of the reference against the peak of the random out-of-flatness (points: mean over the three fields; bars: their
range). (a) Median change of the final displacement field (\relL{}) and of the crush shortening between the perturbed and the control
runs, on the 3 and 4\,mm meshes; dotted lines: solver repeatability. (b) Test-A displacement error of the unchanged models against the
perturbed references on the 3\,mm mesh (mean over the designs and seeds).}
\label{fig:refsens}
\end{figure}

\begin{table}[htbp]\centering\small
\caption{Change of the reference between the perturbed and the control runs, in \% (ranges over the three fields): \relL{} of the
final displacement field (mean / median over the 24 designs) and of stress and plastic strain (layer means, mean over the designs),
and the median change of the crush shortening; numbers of designs with a displacement change above 10\,\%, whose folded zone moves
(an end by more than 20\,mm), and whose folds are not symmetric (A or E segments); and the range of the mean test-A displacement
errors of the four models of Table~\ref{tab:scorecard} against the perturbed references (each model averaged over its seeds and the
three fields). Control: the rerun without a field against the stored dataset, and the model errors against the rerun.}
\label{tab:refsens}
\setlength{\tabcolsep}{3pt}\footnotesize
\resizebox{\textwidth}{!}{%
\begin{tabular}{lccccccc}
\toprule
peak of the random field & displacement & stress / strain & crush shortening & $n_{>10\%}$ & fold zone moved & not symmetric & model errors \\
\midrule
\multicolumn{8}{@{}l}{\emph{3\,mm mesh}} \\
control (rerun) & 0.04 / 0.02 & 0.8 / 0.2 & 0.01 & 0 & 0 & 0 & 3.7--6.2 \\
0.001\,mm & 4.1--5.9 / 0.59--0.84 & 8.7--10.1 / 9.0--11.3 & 0.17--0.30 & 2--3 & 2--4 & 0 & 3.5--5.7 \\
0.002\,mm & 3.2--5.1 / 1.19--1.62 & 10.7--12.5 / 10.4--13.3 & 0.39--0.52 & 1--2 & 2--3 & 0 & 4.9--6.4 \\
0.004\,mm & 8.2--10.3 / 2.63--2.95 & 19.1--19.9 / 21.2--24.4 & 0.93--1.14 & 4--6 & 5--7 & 0 & 9.3--10.1 \\
0.01\,mm & 13.4--17.1 / 7.24--11.76 & 26.8--31.9 / 35.5--46.3 & 1.43--2.78 & 6--12 & 9--13 & 0--4 & 16.9--17.7 \\
0.02\,mm & 16.2--25.5 / 15.46--21.06 & 31.5--41.0 / 46.5--64.9 & 2.54--4.12 & 15--20 & 14--15 & 4 & 22.6--23.1 \\
0.04\,mm & 27.8--31.0 / 23.83--29.64 & 40.0--42.7 / 67.6--72.2 & 4.18--4.49 & 22--23 & 16--17 & 10--13 & 30.2--30.9 \\
\midrule
\multicolumn{8}{@{}l}{\emph{4\,mm mesh}} \\
control (rerun) & 0.06 / 0.02 & 1.0 / 0.2 & 0.01 & 0 & 0 & 0 & 2.9--7.3 \\
0.001\,mm & 0.9--3.3 / 0.61--0.81 & 6.1--8.3 / 3.6--7.1 & 0.20--0.34 & 0--1 & 1--2 & 0 & 3.0--7.4 \\
0.002\,mm & 4.9--7.6 / 1.12--1.87 & 12.4--16.1 / 11.9--16.6 & 0.36--1.29 & 2--6 & 4--7 & 0 & 7.9--10.8 \\
0.004\,mm & 10.4--12.9 / 2.76--3.16 & 20.8--22.1 / 23.5--25.9 & 0.86--1.63 & 6--7 & 7 & 0 & 12.9--14.9 \\
0.01\,mm & 16.0--19.9 / 9.46--13.35 & 27.1--32.3 / 37.1--43.8 & 1.58--2.11 & 10--13 & 11--13 & 0 & 19.8--21.4 \\
0.02\,mm & 20.7--25.1 / 13.29--24.57 & 34.4--37.5 / 51.0--58.2 & 2.25--3.81 & 17--18 & 11--16 & 1--4 & 26.2--28.1 \\
0.04\,mm & 26.8--29.1 / 25.30--27.19 & 39.6--42.2 / 63.4--68.2 & 2.88--5.38 & 21--23 & 15--19 & 5--11 & 33.2--34.5 \\
\bottomrule
\end{tabular}}
\end{table}

Figure~\ref{fig:refsens} and Table~\ref{tab:refsens} show the change of the reference. The median change of the final displacement
field grows steadily with the peak, with practically the same values on the two meshes; fields of the same peak change the reference
by similar amounts but do not always switch the same designs. Up to 0.004\,mm all designs keep the symmetric mode; from 0.01\,mm on the
3\,mm mesh and from 0.02\,mm on the 4\,mm mesh some designs develop segments that depart from it (asymmetric or extensional, A or E in
the notation of \cite{langseth}), as some of the tests did. The errors of the unchanged models follow the change of the reference:
from 0.004\,mm the mean errors of all models lie within about 1 point of each other on the 3\,mm mesh and within about 2 points on
the 4\,mm mesh. The results rest on three fields per peak and on assumed correlation lengths; they show the sensitivity of the
reference, not the distribution of its scatter.

Already at 0.001\,mm the folded zone of some designs moves as a whole, and whether it moves depends on the random field, that is, on
its seed, and not only on its peak. Figure~\ref{fig:refsens_folds} shows an example: for test-A design ta016, two of the three fields
of this peak move the folds from the impacted to the clamped end, while the third leaves them as in the control run.

\par\medskip\noindent\begin{minipage}{\textwidth}\centering
\figorplaceholder{0.724\textwidth}{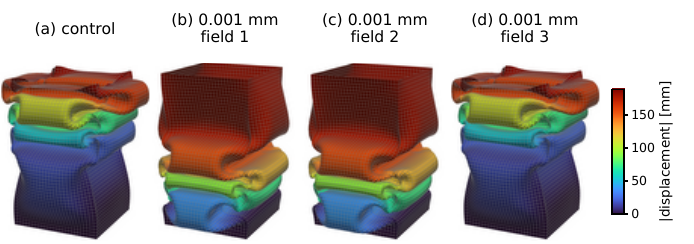}{Test-A design ta016, final frame: control run and three random out-of-flatness fields of 0.001 mm peak (different seeds).}
\captionof{figure}{Final frame of test-A design ta016 ($t=2.20$\,mm, $v_i=15.0$\,m/s) on the 3\,mm mesh, colored by $|$displacement$|$
(one scale): (a) the control run with the deterministic trigger of the dataset model (0.03\,mm); (b)--(d) fields 1--3 of 0.001\,mm
peak, each from a different seed. Fields 1 and 2 move the folded zone from the impacted end (56--308\,mm above the clamp) to the
clamped end (2--266\,mm): the displacement field changes by 36 and 37\,\%, and the final shortening is 178 and 179 instead of
189\,mm. Field 3 leaves the fold pattern of the control run unchanged (0.6\,\%).}
\label{fig:refsens_folds}
\end{minipage}\par\medskip

\ifbumper
\section{The PhysicsNeMo bumper example}\label{app:bumper}

The bumper-beam example of PhysicsNeMo \cite{physicsnemo} is a second example outside the dataset, with a different geometry, mesh,
design parameterization, and deformation regime: the mild, spatially confined bending of a bumper beam under a lateral pole impact
(13\,676-node shell mesh, two varying design inputs, ten output frames, one through-thickness value per field). Its dataset \cite{bumperdata}, generated from the OpenRadioss bumper-beam model of Altair Engineering
\cite{altairbumper}, provides 124 training and 7 validation designs (122 training designs for CrashBoxNet and DeepONet, whose loaders skip two designs with an additional
output state). Because the example ships no test split, 24 additional test designs were generated: a Latin hypercube over the thickness
and pole-position ranges of the training designs, simulated with the example's public OpenRadioss deck and converted to its field
definitions. They were not used for any choice. The OpenRadioss model is licensed for non-commercial use (CC BY-NC 4.0); no data or trained models
of this example are released.

No recipe was changed for this example; every model uses a recipe fixed elsewhere. GeoTransolver uses the recipe shipped with the example
(Muon optimizer, batch size 1, 10\,000 epochs), adapted to the published data, and in addition the same recipe with the 2000-epoch
budget of the tube protocol. CrashBoxNet and DeepONet use their final tube recipes (Appendix~\ref{app:hyper}), and
POD--GP is fitted as on the tube, with the number of modes chosen on the validation designs. The networks are trained with three seeds
and evaluated at their final epoch (DeepONet: best validation checkpoint).

Table~\ref{tab:bumper} lists the results. On the test designs, CrashBoxNet
has the lowest mean displacement and stress errors (2.3 and 17.8\,\%); its plastic-strain
error and that of GeoTransolver with 10\,000 epochs are similar (16.4 and 16.9\,\%). Figure~\ref{fig:bumper} shows the final-frame
equivalent plastic strain of one test design, predicted by CrashBoxNet and by GeoTransolver with 10\,000 epochs (seed 0 each); on
this design their displacement errors are 1.2 and 2.0\,\%, and their plastic-strain errors 7.9 and 10.1\,\%.

\begin{figure}[htbp]\centering
\figorplaceholder{\textwidth}{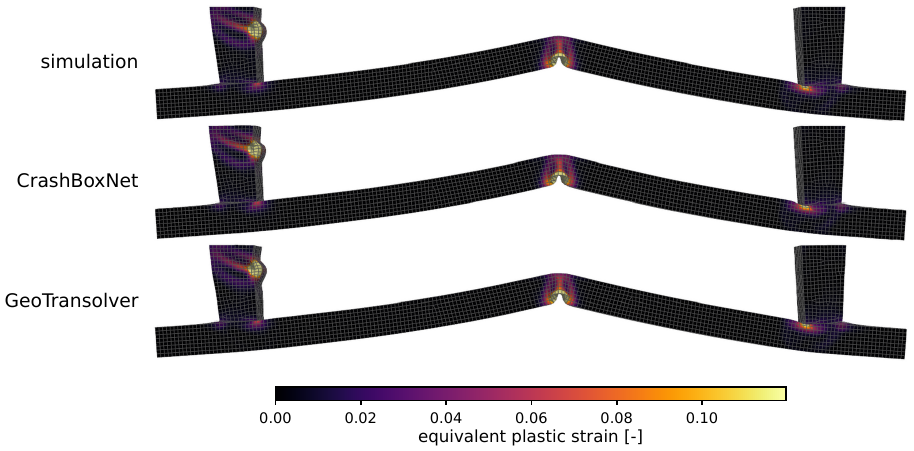}{Bumper test design Run313, final frame, equivalent plastic strain: simulation, CrashBoxNet, GeoTransolver.}
\caption{PhysicsNeMo bumper example, test design Run313 (thickness factor 1.74, pole at $y=-75.7$\,mm), final frame: equivalent
plastic strain on the deformed mesh for the simulation, CrashBoxNet (tube recipe, 2000 epochs), and GeoTransolver (shipped recipe,
10\,000 epochs), seed 0 each, one color scale (up to the 99th percentile of the three fields, 0.12; the few higher values, up to
0.49, are shown at its upper end). The design is one of the 24 additional test designs, simulated with the example's
OpenRadioss deck; the example's dataset \cite{bumperdata} and these simulations are based on the OpenRadioss bumper-beam model of
Altair Engineering \cite{altairbumper} (CC BY-NC 4.0).}
\label{fig:bumper}
\end{figure}

\begin{table}[htbp]\centering\small
\caption{PhysicsNeMo bumper example: \relL{} in \% at the final frame on the 7 validation designs of the example and on 24 additional
test designs; mean $\pm$ sd over three seeds (POD--GP: deterministic), and training time per seed on an NVIDIA RTX 3090, estimated from 25-epoch runs (validation excluded).}
\label{tab:bumper}
\setlength{\tabcolsep}{3pt}
\resizebox{\textwidth}{!}{%
\begin{tabular}{llccccccc}
\toprule
 & & \multicolumn{3}{c}{validation (7)} & \multicolumn{3}{c}{test (24)} & time \\
\cmidrule(lr){3-5}\cmidrule(lr){6-8}
model & training & displacement & stress & plastic strain & displacement & stress & plastic strain & [h] \\
\midrule
CrashBoxNet & tube recipe, 2000 epochs & 1.75 $\pm$ 0.09 & 16.87 $\pm$ 0.95 & 12.23 $\pm$ 0.73 & 2.31 $\pm$ 0.04 & 17.81 $\pm$ 0.04 & 16.35 $\pm$ 0.32 & 1.9 \\
GeoTransolver & shipped recipe, 10\,000 epochs & 3.39 $\pm$ 0.85 & 21.10 $\pm$ 2.45 & 14.04 $\pm$ 0.88 & 4.25 $\pm$ 0.63 & 21.02 $\pm$ 1.56 & 16.90 $\pm$ 0.85 & 64 \\
GeoTransolver & shipped recipe, 2000 epochs & 2.52 $\pm$ 0.53 & 21.72 $\pm$ 0.86 & 15.19 $\pm$ 1.34 & 3.22 $\pm$ 0.30 & 22.26 $\pm$ 0.72 & 18.82 $\pm$ 0.64 & 12.7 \\
DeepONet & tube recipe, 400\,000 steps & 3.55 $\pm$ 0.08 & 28.32 $\pm$ 0.65 & 30.69 $\pm$ 1.49 & 5.37 $\pm$ 0.22 & 31.12 $\pm$ 0.75 & 42.72 $\pm$ 0.81 & --- \\
POD--GP & as on the tube & 1.98 & 21.60 & 22.03 & 2.50 & 21.81 & 31.13 & --- \\
\bottomrule
\end{tabular}}
\end{table}

\fi

\section{Training and inference cost}\label{sec:cost}

Table~\ref{tab:cost} summarizes the computational cost of the three neural models on a single NVIDIA RTX 3090 (24\,GB), for
the 3\,mm benchmark mesh and the 4\,mm companion mesh. All times come from short runs of the final configurations (25 epochs;
20\,000 steps for DeepONet), each with the GPU to itself, and are extrapolated to the full training budgets.

On the 3\,mm mesh, one complete training run takes about 1.8\,h for CrashBoxNet, 2.1\,h for GeoTransolver,
and 1.4\,h for DeepONet. On the coarser 4\,mm mesh CrashBoxNet becomes faster (about 1.4\,h), whereas the time per epoch of
GeoTransolver hardly changes. The same holds for prediction: at equal (bf16) precision, CrashBoxNet predicts a full trajectory
about 1.6 times faster than GeoTransolver on the 3\,mm mesh and 2.2 times faster on the 4\,mm mesh. During training, the peak GPU
memory at batch size 2 stays between 6.7 and 7.5\,GB on the 3\,mm mesh, so all final configurations fit comfortably on a 24\,GB GPU.

POD--GP runs on a CPU. On a laptop (Intel Core i5-1245U), fitting all three fields on the 3\,mm mesh, including the choice of the
number of modes, takes about 2\,min (plus about half a minute to read the data) with a peak memory of 9\,GB, and predicting one
design takes about 0.6\,s.

For comparison, one OpenRadioss simulation (one process with two threads) takes about 12 to 42\,min on
the 3\,mm mesh and 5 to 19\,min on the 4\,mm mesh, depending on the end time. A neural surrogate therefore predicts a design about four to five orders of magnitude faster
than the simulation, and POD--GP about three orders faster. These comparisons cross hardware classes and leave out the cost of
training and of generating the data.

\begin{table}[htbp]\centering\small
\caption{Computational cost on one NVIDIA RTX 3090, 3 and 4\,mm meshes. Inference: full 40-frame trajectory of one design,
without / with \texttt{torch.compile}; GeoTransolver in its default single precision, the other networks in bf16 (in parentheses:
GeoTransolver in bf16). Training: median time per epoch, without validation (DeepONet: per 1000 steps). Simulation: shortest /
median / longest end time.}
\label{tab:cost}
\setlength{\tabcolsep}{4pt}\footnotesize
\resizebox{\textwidth}{!}{%
\begin{tabular}{lccccc}
\toprule
 & & \multicolumn{2}{c}{inference (1 case, full trajectory)} & \multicolumn{2}{c}{training (per epoch)} \\
\cmidrule(lr){3-4}\cmidrule(lr){5-6}
 & params & 3\,mm & 4\,mm & 3\,mm & 4\,mm \\
\midrule
\textbf{CrashBoxNet} & 3.86\,M & 11.3 / 7.0\,ms & 6.4 / 4.2\,ms & 3.3\,s & 2.6\,s \\
GeoTransolver & 7.28\,M & 36.7 / 31.8\,ms (11.3\,ms) & 21.2 / 19.8\,ms (9.2\,ms) & 3.8\,s & 3.9\,s \\
DeepONet & 3.96\,M & 36.8 / 36.6\,ms & 20.2 / 20.1\,ms & 12.4\,s$^{*}$ & 12.2\,s$^{*}$ \\
OpenRadioss solver & --- & 709 / 1307 / 2541\,s & 296 / 555 / 1153\,s & --- & --- \\
\bottomrule
\multicolumn{6}{@{}l}{$^{*}$per 1000 steps.}
\end{tabular}}
\end{table}

{\small
\bibliographystyle{unsrt}
\bibliography{references}
}

\end{document}